\documentclass{article}

\usepackage[T1]{fontenc}
\usepackage{microtype}
\usepackage{graphicx}
\usepackage{booktabs}
\usepackage{amsmath,amssymb}
\PassOptionsToPackage{hyphens}{url}
\usepackage{hyperref}
\usepackage[preprint]{icml2027}
\usepackage{colortbl}

\icmltitlerunning{Narrow Visual States for Efficient Robot Policies}
\newcommand{\method}{\textsc{Closure}}
\newcommand{\sg}{\operatorname{sg}}
\newcommand{\Attn}{\operatorname{Attn}}
\definecolor{modelrowbackground}{HTML}{EDEDED}
\definecolor{closurerowbackground}{HTML}{EEF3FA}
\definecolor{k64label}{HTML}{CE202B}
\definecolor{k128label}{HTML}{007946}
\definecolor{githubpink}{HTML}{BD276F}
\newcommand{\budgetdivider}{%
  \multispan{9}\vrule width0pt height0.25pt depth2.8pt%
  \xleaders\hbox{\rule{3pt}{0.25pt}\kern2pt}\hfill\kern0pt\\%
}
\newcommand{\modelrow}[2]{%
  \rowcolor{modelrowbackground}[0pt][0pt]%
  \multicolumn{#1}{@{}c@{}}{\strut#2}%
}


\begin{document}
\raggedbottom
\setlength{\dbltextfloatsep}{11pt plus 2pt}

\twocolumn[
\icmltitle{CLOSURE-VLA: Narrow Visual States for Efficient Robot Policies}
\icmlsetsymbol{corresponding}{*}
\icmlsetsymbol{secondauthor}{\ensuremath{\dagger}}
\begin{icmlauthorlist}
\icmlauthor{Youwen Xu}{ecust}
\icmlauthor{Yunjie Tan}{hhs,secondauthor}
\icmlauthor{Rongxiang Zeng}{rwth,secondauthor}
\icmlauthor{Jing Guo}{hhs}
\icmlauthor{Zhijian Wu}{westlake}
\icmlauthor{Zhiyu Zhang}{ecust}
\icmlauthor{Zhe Wang}{ecust}
\icmlauthor{Yixian Li}{hhs,corresponding}
\end{icmlauthorlist}
\icmlaffiliation{ecust}{East China University of Science and Technology\newline}
\icmlaffiliation{hhs}{HHS Robotics\quad}
\icmlaffiliation{rwth}{RWTH Aachen University\newline}
\icmlaffiliation{westlake}{Westlake University}
\icmlcorrespondingauthor{Yixian Li}{jerry.li@hhsrobotics.cn}
\icmlkeywords{Vision-language-action models, robot manipulation, efficient inference}
\vskip 1pt
{\centering
\captionsetup{type=figure,skip=2pt}
\includegraphics[width=0.9\textwidth]{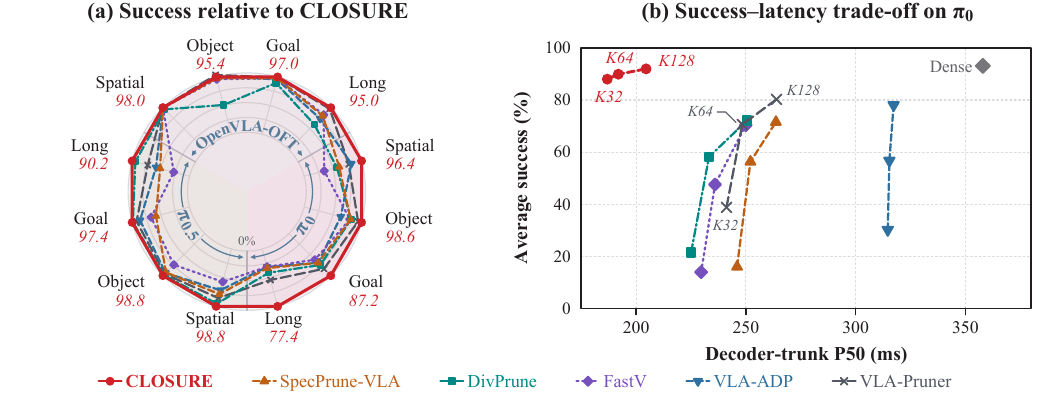}\par
\caption{\textbf{LIBERO success and decoder-trunk latency.} Numbers in (a) give raw success (\%). In (b), $K$ counts visual positions across both camera views. It is the number processed at full width by CLOSURE and the target number retained by pruning baselines.}
\label{fig:libero-overview}
\vskip 2pt}
]

\printAffiliationsAndNotice{\textsuperscript{\ensuremath{\dagger}}Co-second authors.\newline}

{\setlength{\leftmargini}{10pt}
\begin{abstract}
Robot policies run hundreds of visual positions at full width each time they predict an action. CLOSURE-VLA allocates full-width computation and attention access separately. After a shared prefix, 64 visual positions stay wide and the other 448 carry independently updated 128-dimensional states at their original positions. We freeze the backbone and fit the narrow pathway on demonstrations using student-path readouts on OpenVLA-OFT, prefix key/value targets on flow policies, and action supervision on both. On OpenVLA-OFT, CLOSURE reaches 96.35\% average LIBERO success versus 96.95\% for dense, with a 1.91$\times$ decoder-trunk and 1.34$\times$ full-policy speedup. Against matched-prefix dense, full-policy speedups average 1.30$\times$ on $\pi_0$ and 1.31$\times$ on $\pi_{0.5}$. Success is 89.90\% and 96.30\%, compared with 93.10\% and 96.75\% for the native dense policies. On 400 paired $\pi_0$ starts, CLOSURE solves 362 episodes and spatial-PCA deletion at K88 solves 262. Their full-policy median latencies differ by at most 0.55\,ms per suite on an A800. On $\pi_{0.5}$, CLOSURE solves 390/400 starts versus 341/400 for spatial-PCA deletion at K80, at an extra 7.47--7.94\,ms per query.
% GitHub mark from Primer Octicons (mark-github-16.svg).
% Hugging Face mark from the Hugging Face brand assets (hf-logo.svg).
\unskip\space{\hypersetup{urlcolor=githubpink}%
\href{https://github.com/Gerard-Devlin/CLOSURE}{\raisebox{-0.5pt}{\includegraphics[height=8pt]{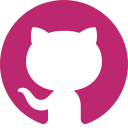}}\,Code}%
\enspace\href{https://huggingface.co/GerardDevlin/CLOSURE-weights}{\raisebox{-0.5pt}{\includegraphics[height=8pt]{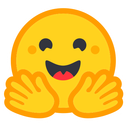}}\,HF weights}}
\end{abstract}}

\section{Introduction}

Vision-language-action (VLA) policies process visual context each time they choose the robot's next commands \citep{kim2024openvla,kim2025oft}. OpenVLA-OFT predicts eight commands from two views in one pass. It runs all 512 visual positions at the same width as language, proprioception, and action positions. How much of that computation can we remove while keeping the visual context useful to the policy?

\begin{figure*}[t]
  \centering
  \includegraphics[width=0.90\textwidth]{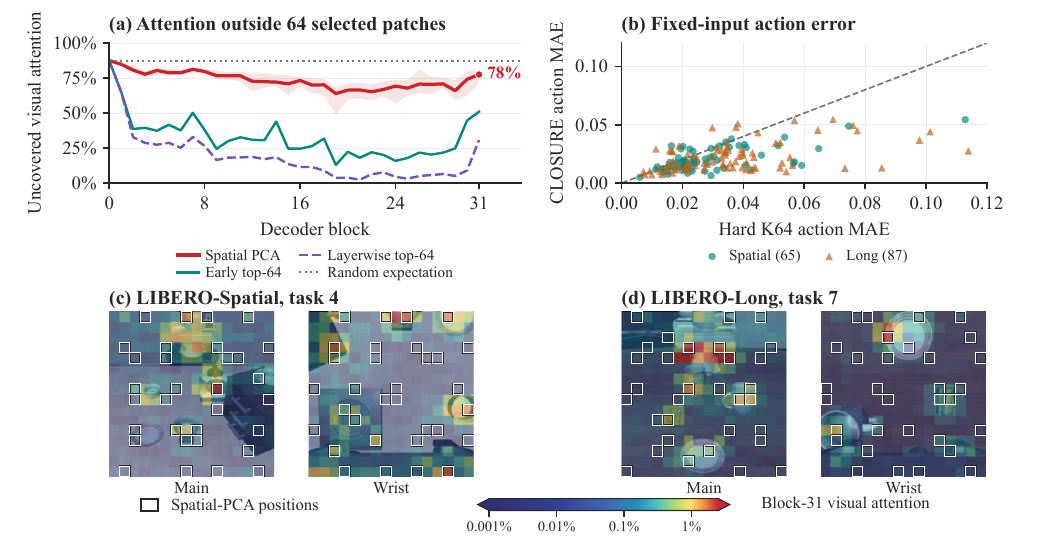}
  \caption{\textbf{Visual attention and action error at a fixed wide budget.}
  (a) Median attention outside 64 patches, normalized over both views, on 40 initial OFT observations. We average 32 heads and action slots 1, 19, 37, and 56. Shading gives the spatial-PCA interquartile range. (b) Paired action MAE against dense, holding the input and 64 wide positions fixed (Appendix~\ref{app:oft-ablation}). Points below the diagonal favor CLOSURE. (c,d) Block-31 attention on both camera views for the Spatial and Long tasks nearest their suite medians. The spatial-PCA outlines overlap the block-31 top 64 at 12 and 14 patches, respectively.}
  \label{fig:motivation}
\end{figure*}

Deletion and merging reduce the number of states, while work on token routing and value compression varies the computation assigned to the retained states \citep{bolya2023tome,du2026acl,yang2026reroute,jiang2026rolesub}. We ask whether a frozen policy benefits from access to more positions at reduced width. In dense OFT, 78\% of block-31 visual attention falls outside the 64 spatial-PCA positions in the median of 40 initial observations. Block-1 top-64 selection leaves 51\% outside at block 31, block-31 top-64 leaves 31\%, and random selection leaves an expected 87.5\%. These are proportions of visual attention. Values at the omitted positions also determine the readout change. Figure~\ref{fig:motivation} shows the corresponding action test with the same wide positions.

\textbf{CLOSURE-VLA} keeps each visual position addressable in attention. After a shared prefix, the frozen blocks process 64 visual positions and all nonvisual positions at full width. Narrow residual states at the other 448 positions generate queries, keys, and values, then update from the current layer's readout. The native visual feed-forward sublayers run only on the wide positions. On OFT, the joint decoder includes the action slots and we distill a student-conditioned readout and the eight-step chunk. On $\pi_0$ and $\pi_{0.5}$, the narrow pathway builds a prefix cache for the action expert. We supervise that cache and the predicted actions.

On LIBERO, CLOSURE speeds up the full policy by 1.34$\times$ on OFT against dense and by 1.30$\times$ and 1.31$\times$ on the flow models against matched-prefix dense. On OFT Long, holding the 64 wide positions fixed lowers action MAE from 0.03551 with deletion to 0.02236 with narrow states (Appendix~\ref{app:oft-ablation}). On $\pi_0$, CLOSURE gains 25 points over PCA Hard K88 across 400 paired starts at a 0.42\% difference in matrix FLOPs, and loses 3.20 points relative to native dense across the four full suites.

\begin{figure*}[t]
  \centering
  \includegraphics[width=0.95\textwidth]{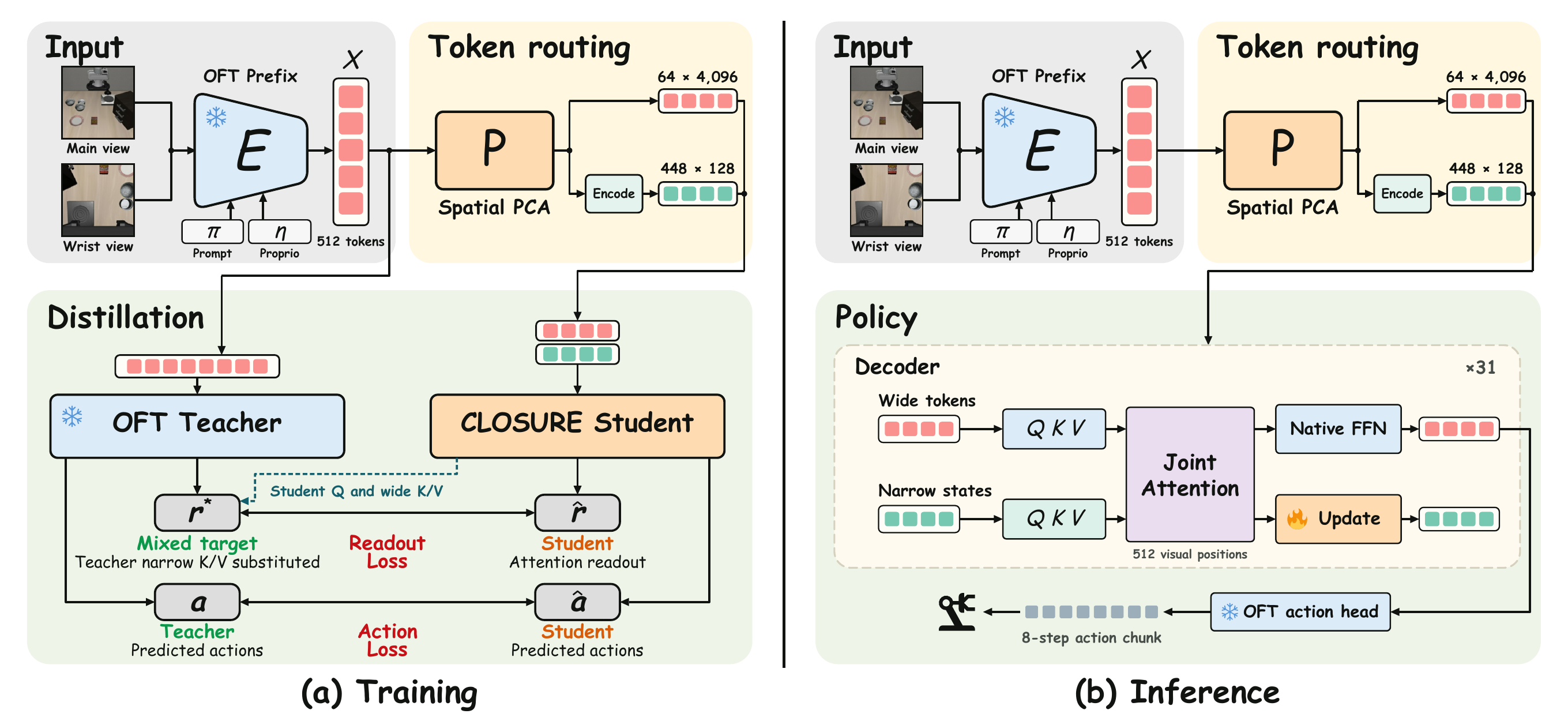}
  \caption{\textbf{CLOSURE-VLA on OpenVLA-OFT.} The frozen prefix processes both views, the instruction and proprioception. At the width split, 64 visual positions stay wide and 448 become narrow states. Both paths contribute to attention at their original positions. During training, the readout target substitutes dense teacher K/V at the narrow positions under the student's queries and wide K/V. The original action head predicts one eight-step chunk per query.}
  \label{fig:architecture}
\end{figure*}

\section{Related Work}

\paragraph{Robot policies and efficient action decoding.}
RT-2 and OpenVLA cast control as autoregressive token prediction \citep{zitkovich2023rt2,kim2024openvla}. ACT predicts action chunks, Diffusion Policy uses iterative denoising, and the $\pi$ family generates continuous chunks with flow matching \citep{zhao2023act,chi2023diffusion,black2025pi0,physicalintelligence2025pi05}. BehaviorVLA models task phase in its continuous action decoder \citep{hu2026behavior}. OpenVLA-OFT predicts actions in parallel, AdaVLA adapts the number of flow steps, and QuantVLA reduces numerical precision \citep{kim2025oft,han2026adavla,zhang2026quantvla}. CLOSURE changes visual-state computation and preserves each backbone's action decoder and step count.

\paragraph{Visual efficiency in VLA.}
VLA-Cache reuses computation across observations, SP-VLA switches between policies, and FlashVLA reuses actions \citep{xu2025cache,li2025spvla,tan2025flashvla}. SpecPrune-VLA and VLA-Pruner combine current and historical evidence, VLA-ADP gates pruning with recent motion, and FastVLA adjusts the retention budget online \citep{wang2025specprune,liu2026pruner,pei2025adp,xu2026fastvla}. SAFE-Pruner forecasts deeper saliency, SAPrune calibrates pruning layers, and ActPrune uses action-induced geometry before vision encoding \citep{ma2026safe,shi2026saprune,moon2026actprune}.
CogVLA and SemanticVLA learn instruction-guided visual compression \citep{li2025cogvla,li2025semanticvla}. LightVLA uses differentiable selection, VLA-ACL trains its scorer on action consistency, and APS-VLA uses future visual prediction as auxiliary supervision \citep{jiang2025lightvla,du2026acl,xing2026apsvla}. RoleSub reduces value-vector width after token selection while retaining the query and key paths \citep{jiang2026rolesub}. CLOSURE maintains a low-dimensional residual state at each nonwide visual position, uses it to produce Q/K/V, and updates it through depth.

\paragraph{Visual compression and conditional computation.}
DynamicViT removes tokens across vision layers, ToMe merges similar tokens, and Evo-ViT preserves the spatial grid by updating placeholder tokens through a shared representative \citep{rao2021dynamicvit,bolya2023tome,xu2022evovit}. In VLMs, FastV uses early attention, SparseVLM uses text-guided sparsification, DivPrune selects diverse subsets, and PyramidDrop reduces token counts with depth \citep{chen2024fastv,zhang2025sparsevlm,alvar2025divprune,xing2024pyramiddrop}. Reroute defers tokens for possible reuse, and Patch-to-Prune substitutes fixed proxies for selected projection outputs while preserving token positions \citep{yang2026reroute,chowdhury2026p2p}. Mixture-of-Depths routes tokens through layer computation, and MatFormer trains nested feed-forward widths \citep{raposo2024mod,devvrit2023matformer}. CLOSURE uses each narrow position's own attention readout to update its state inside the frozen policy's visual prefix or joint decoder.

% Queue the main results table before the transition to Experiments.
\begin{table*}[!t]
  \caption{\textbf{LIBERO accuracy and decoder-trunk efficiency.} Each suite uses 500 episodes. Rel.\ Acc.\ is relative to Dense. CLOSURE's K counts full-width positions. P50 averages suite medians. Parentheses give matched-prefix speedups. Bold marks the best compressed results. \textsuperscript{*}VLA-ADP also uses dense queries. See Appendices~\ref{app:timing} and~\ref{app:pi-timing} for timing and Table~\ref{tab:trunk-flops} for FLOPs.}
  \label{tab:main}
  \centering
  \small
  \setlength{\tabcolsep}{5.2pt}
  \setlength{\arrayrulewidth}{0.25pt}
  \renewcommand{\arraystretch}{0.91}
  \begin{tabular}{lrrrr|rr|rc}
  \toprule
  & \multicolumn{6}{c}{Success rate (\%)} & \multicolumn{2}{c}{Decoder trunk} \\
  \cmidrule(lr){2-7}\cmidrule(l){8-9}
  Method & Spatial & Object & Goal & Long & Average & Rel.\ Acc.
  & P50 (ms) & Speedup \\
  \midrule
  \modelrow{9}{OpenVLA-OFT} \\
  % Generated from the accuracy and latency snapshots in data/.
Dense OFT & 98.20 & 98.40 & 96.80 & 94.40 & 96.95 & 100.00 & 49.16 & $1.00\times$ \\
\rowcolor{closurerowbackground}
\textbf{CLOSURE} \textcolor{k64label}{K64} & 98.00 & 95.40 & \textbf{97.00} & \textbf{95.00} & \textbf{96.35} & \textbf{99.38} & \textbf{25.75} & \textbf{1.91}$\times$ \\
VLA-ACL \textcolor{k64label}{k64} & \textbf{98.80} & 96.60 & 95.80 & 93.80 & 96.25 & 99.28 & 27.60 & $1.78\times$ \\
VLA-Pruner & 98.00 & \textbf{98.80} & 96.00 & 92.40 & 96.30 & 99.33 & 42.05 & $1.17\times$ \\
FastV \textcolor{k64label}{K64} & 97.80 & 91.60 & 94.80 & 78.80 & 90.75 & 93.60 & 33.01 & $1.48\times$ \\
DivPrune \textcolor{k64label}{K64} & 94.20 & 48.80 & 86.80 & 57.40 & 71.80 & 74.06 & 35.39 & $1.38\times$ \\
SpecPrune-VLA \textcolor{k64label}{K64} & 97.80 & 93.00 & 94.80 & 76.60 & 90.55 & 93.40 & 57.61 & $0.85\times$ \\
VLA-ADP \textcolor{k64label}{K64}\textsuperscript{*} & 97.40 & 96.20 & 93.00 & 70.40 & 89.25 & 92.06 & 48.95 & $1.00\times$ \\
\midrule
\modelrow{9}{$\pi_0$} \\
Dense & 98.00 & 97.40 & 94.80 & 82.20 & 93.10 & 100.00 & 359.35 & $1.00\times$ \\
\rowcolor{closurerowbackground}
\textbf{CLOSURE} \textcolor{k64label}{K64} & 96.40 & \textbf{98.60} & 87.20 & 77.40 & 89.90 & 96.56 & \textbf{193.20} & \textbf{1.86}$\times$ ($1.40\times$) \\
FastV \textcolor{k64label}{K64} & 33.60 & 78.40 & 54.20 & 24.00 & 47.55 & 51.07 & 239.83 & $1.50\times$ \\
DivPrune \textcolor{k64label}{K64} & 55.00 & 80.40 & 65.20 & 32.00 & 58.15 & 62.46 & 236.76 & $1.52\times$ \\
SpecPrune-VLA \textcolor{k64label}{K64} & 58.80 & 79.80 & 60.80 & 25.80 & 56.30 & 60.47 & 256.52 & $1.40\times$ \\
VLA-ADP \textcolor{k64label}{K64}\textsuperscript{*} & 79.20 & 62.80 & 60.60 & 24.20 & 56.70 & 60.90 & 317.74 & $1.14\times$ \\
VLA-Pruner \textcolor{k64label}{K64} & 75.00 & 92.60 & 73.00 & 41.80 & 70.60 & 75.83 & 249.95 & $1.44\times$ \\
\budgetdivider
\rowcolor{closurerowbackground}
\textbf{CLOSURE} \textcolor{k128label}{K128} & \textbf{97.20} & 98.00 & \textbf{93.40} & \textbf{79.20} & \textbf{91.95} & \textbf{98.76} & 205.30 & $1.75\times$ ($1.32\times$) \\
FastV \textcolor{k128label}{K128} & 70.80 & 96.40 & 76.00 & 38.00 & 70.30 & 75.51 & 253.82 & $1.42\times$ \\
DivPrune \textcolor{k128label}{K128} & 79.20 & 90.20 & 77.00 & 42.20 & 72.15 & 77.50 & 254.25 & $1.42\times$ \\
SpecPrune-VLA \textcolor{k128label}{K128} & 78.00 & 95.00 & 78.40 & 34.80 & 71.55 & 76.85 & 268.10 & $1.34\times$ \\
VLA-ADP \textcolor{k128label}{K128}\textsuperscript{*} & 92.00 & 94.20 & 73.00 & 53.00 & 78.05 & 83.83 & 319.56 & $1.13\times$ \\
\midrule
\modelrow{9}{$\pi_{0.5}$} \\
Dense & 98.20 & 98.80 & 97.80 & 92.20 & 96.75 & 100.00 & 420.05 & $1.00\times$ \\
\rowcolor{closurerowbackground}
\textbf{CLOSURE} \textcolor{k64label}{K64} & \textbf{98.80} & \textbf{98.80} & \textbf{97.40} & \textbf{90.20} & \textbf{96.30} & \textbf{99.53} & \textbf{253.03} & \textbf{1.66}$\times$ ($1.39\times$) \\
FastV \textcolor{k64label}{K64} & 56.60 & 73.20 & 65.20 & 24.80 & 54.95 & 56.80 & 294.27 & $1.43\times$ \\
DivPrune \textcolor{k64label}{K64} & 94.20 & 97.00 & 96.20 & 85.20 & 93.15 & 96.28 & 290.03 & $1.45\times$ \\
SpecPrune-VLA \textcolor{k64label}{K64} & 77.80 & 91.40 & 57.00 & 46.20 & 68.10 & 70.39 & 308.59 & $1.36\times$ \\
VLA-ADP \textcolor{k64label}{K64}\textsuperscript{*} & 71.00 & 92.60 & 84.00 & 52.80 & 75.10 & 77.62 & 392.84 & $1.07\times$ \\
VLA-Pruner \textcolor{k64label}{K64} & 84.60 & 94.60 & 90.00 & 65.60 & 83.70 & 86.51 & 312.62 & $1.36\times$ \\
 
  \bottomrule
  \end{tabular}
\end{table*}

\paragraph{Attention distillation.}
MiniLM distills teacher attention distributions and value relations \citep{wang2020minilm}. CLOSURE supervises the readout induced by teacher keys and values at narrow positions, with the student's queries and wide states held fixed. It also distills the final action chunk.

\section{Method}
\label{sec:method}

Figure~\ref{fig:architecture} shows the width split and joint-attention decoder on OFT. We use zero-based block indices. The visual input has two $16\times16$ patch grids. In OFT, block 0 operates at native width $d=4096$ on every position. On $\pi_0$ and $\pi_{0.5}$, the same split applies to the vision-language prefix that supplies the action expert's K/V cache.

\subsection{Spatial width allocation}

We partition each view into 16 groups of $4\times4$ patches. The selector concatenates the rotary-positioned key and unrotated value from the block-1 probe, scaling each component by its visual RMS. It centers these descriptors within each group and takes the patches at the two extremes of the leading principal direction. The full-width set $R$ contains the 32 selected visual positions per camera and every nonvisual position. The narrow set $D$ contains the remaining 448 visual positions. A fitted affine encoder maps the normalized block-0 outputs at positions in $D$ to $Z^1\in\mathbb{R}^{448\times r}$ with $r=128$. The online selector computes PCA per input. The encoder uses separate PCA on training-set K/V before RoPE (Appendix~\ref{app:training}). Each policy query initializes a new state and width assignment. The assignment stays fixed through depth.

\subsection{Joint attention at the original positions}

At each remaining block, the wide positions produce native Q/K/V projections. The narrow positions use block-specific affine maps of $Z^\ell$. After projection, both routes are assembled in the original sequence order. Shared attention uses the native head layout, RoPE, and visibility mask. The output at each wide position passes through the frozen attention output projection, residual connection, and feed-forward sublayer.

For each narrow position, let $o_i^\ell$ denote its attention output before the native output projection. A fixed projection $P$ reduces this output to $r$ channels and the update is
\begin{equation}
 z_i^{\ell+1}=z_i^\ell+W_2^\ell\,
 \operatorname{SiLU}\!\left(W_1^\ell[z_i^\ell;P o_i^\ell]+b_1^\ell\right)+b_2^\ell.
 \label{eq:update}
\end{equation}
The final block has no narrow-state update. The native action head reads the 56 full-width action slots and forms an $8\times7$ continuous action chunk. In blocks 1--31, the native feed-forward network processes 64 of the 512 visual positions, an 87.5\% reduction in visual rows. Between decoder blocks, the two widths carry $64d+448r$ visual residual values, 15.2\% of the dense $512d$ count. These counts describe visual states and feed-forward inputs. The attention projections still produce the native head dimensions, and attention spans the full sequence.

\subsection{Readout distillation on the student path}

For OpenVLA-OFT, we fit the encoder and affine readouts to cached states from the frozen dense teacher. The subsequent training stages optimize only the residual updates in Eq.~\eqref{eq:update}. The update at each block starts at zero, so the initial student behaves like a static narrow representation with a separate affine readout at each block.

We evaluate the narrow context under the wide states encountered by the student. Both readouts use its current queries and wide keys and values. The target substitutes the dense teacher projections at the narrow positions.
\begin{align}
 O_R^\ell &= \Attn(Q_R^S,[K_R^S,K_D^S],[V_R^S,V_D^S]),\\
 O_R^{\ell,*} &= \Attn(Q_R^S,[K_R^S,K_D^T],[V_R^S,V_D^T]).
\end{align}
The block loss is
\begin{equation}
 \mathcal{L}_{\rm read}^{\ell} =
 \frac{\|O_R^\ell-\sg(O_R^{\ell,*})\|_F^2}
      {\max\bigl(\|\sg(O_R^{\ell,*})\|_F^2,\epsilon\bigr)}.
 \label{eq:read}
\end{equation}
The concatenations index the original positions. The loss uses all query rows in $R$, including the 56 action slots, with $\epsilon=10^{-8}$ per observation. Teacher K/V appear only in the stop-gradient target. Equation~\eqref{eq:read} measures a local substitution under each student's queries and wide K/V. Its target can therefore differ between students. The flow variants supervise prefix K/V directly (Appendix~\ref{app:pi-timing}). Their expert reads the cache during denoising, after the narrow-state updates are complete.

\subsection{Eight-step action distillation}

The last OFT training stage unrolls the full compressed suffix and matches the native teacher action chunk. Let $A_S,A_T\in\mathbb{R}^{8\times7}$ denote the student and dense teacher action chunks after unnormalization. The action error at step $t$ and channel $j$ is
\[
 E_{t,j}=(A_S)_{t,j}-(A_T)_{t,j}.
\]
The action objective combines $\mathrm{mean}(|E|)$, the average absolute cumulative translation error over all eight prefixes, and a margin loss on the continuous gripper command around its native decision threshold. The prefix term penalizes persistent translation error with the same sign across consecutive commands. The gripper term encourages the student's output to stay on the teacher's side of the threshold. Appendix~\ref{app:training} gives the weights and curriculum.

\section{Experiments}

We evaluate three frozen policies on four LIBERO suites \citep{liu2023libero} (Figure~\ref{fig:libero-overview}). On $\pi_0$, CLOSURE K64 reaches 89.90\% success. The leading K64 and K128 pruning baselines reach 70.60\% and 78.05\% (Table~\ref{tab:main}).

\subsection{OpenVLA-OFT accuracy and latency}

\method{} reduces mean decoder-trunk P50 from 49.16 to 25.75\,ms relative to dense OFT (Table~\ref{tab:main}). Full-policy P50 falls from 94.78 to 70.99\,ms, a 1.34$\times$ speedup (Appendix~\ref{app:timing}). The paired mean success difference is $-0.60$ percentage points (95\% task-bootstrap interval $[-1.8,0.6]$ points). The largest gap is on Object, at 95.40\% versus 98.40\%.

Two basket-placement tasks account for 12 of the 15 net losses on Object. Out of 50 initial states per task, the number of successes drops from 50 to 42 for alphabet soup and from 49 to 45 for butter. In all 12 paired cases, CLOSURE reaches the 35-query limit and dense OFT succeeds in 18--28 queries.

The released VLA-ACL k64 keeps 128 positions across both cameras. CLOSURE uses 1.85\,ms less trunk time and 1.48\,ms less full-policy time at P50 (70.99 versus 72.47\,ms). The success difference is $+0.10$ points (95\% interval $[-1.05,1.25]$). Aligning ACL's action window yields 96.40\% success against CLOSURE's 96.35\% (Appendix~\ref{app:acl_slots}). Figure~\ref{fig:rollouts} shows successful CLOSURE rollouts from the four suites.

FastV leads the four additional OFT K64 pruning ports at 90.75\% average success, 5.60 points below CLOSURE. On the replay shared by these ports, trunk P50 is 33.01\,ms for FastV and 25.77\,ms for CLOSURE (Table~\ref{tab:oft-pruning-latency}).

\subsection{OpenVLA-OFT evaluation protocol}

Each suite has its official base checkpoint and a CLOSURE module fitted from its demonstration training split. Main results use 50 official initial states for each of ten tasks per suite. Each method uses seed 7, the same suite's OFT weights, native reset and step limits, ten settling steps, two cameras, proprioception, a BF16 backbone, and eight commands per policy query. VLA-ACL k64 retains 128 visual positions across two views. It uses the authors' patch scorers and released action window, which starts one slot earlier than OFT's (Appendix~\ref{app:acl_slots}). We use VLA-Pruner's semantic-action configuration with a target visual retention of 25\%.
The CLOSURE deployment files add 102.4\,MiB per suite (Appendix~\ref{app:training}).

On an exclusive NVIDIA A800 with batch size one, we measure each method on the same 20 observations per suite. The CLOSURE measurements use the released width-128 inference path. The observations are arranged as four ordered clips to preserve history-dependent behavior. Policy timing includes preprocessing, selection, the model, and action postprocessing. It excludes simulation. Decoder timing includes method-specific selection. We report arithmetic means of suite-level medians, with separate P90 and trunk details in Appendix~\ref{app:timing}.

\subsection{Cost-matched controls on $\pi_0$ and $\pi_{0.5}$}
\label{sec:pi-ablation}

\paragraph{Protocol.}
We adapt CLOSURE to the frozen LIBERO checkpoints of $\pi_0$ and $\pi_{0.5}$ \citep{black2025pi0,physicalintelligence2025pi05}.

After the first prefix block, both CLOSURE and Hard K64 use the same selector for 64 full-width image positions.
CLOSURE represents the other 448 positions with 128-dimensional states and supplies their keys and values to the action expert. Hard K64 removes these positions.
The action expert reads the resulting prefix cache at each of its ten denoising steps. The policy executes the first five commands per query. Appendix~\ref{app:pi-timing} gives the flow training objective.
The narrow pathway uses every frame from its suite's demonstration training split: 47,611 on Spatial, 60,862 on Object, 46,819 on Goal, and 91,245 on Long.
We verify the initial physical state and first policy observation for each paired rollout and share the sampled action noise at common query indices.

\paragraph{Full-width budget.}
On $\pi_0$, CLOSURE K128 gains 2.05 points over K64 on 2,000 paired starts (95\% task-bootstrap interval $[0.50,3.85]$). The K128 configuration uses two wide positions per $2\times4$ tile and 384 narrow states of width 128. Goal contributes 31 of the 41 net gains, leaving a seven-success gap to dense (Table~\ref{tab:main}).

\begin{figure}[!b]
  \centering
  \includegraphics[width=\columnwidth]{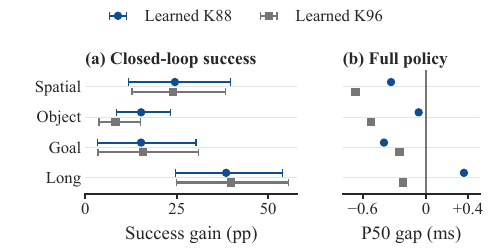}
  \caption{\textbf{Paired $\pi_0$ comparison with learned token selection.} Differences are CLOSURE minus learned K88 (seed 17) or K96 (seed 7). (a) Success difference over 400 shared starts per suite with 95\% task-bootstrap intervals. (b) Signed full-policy P50 gap.}
  \label{fig:matched-policy-latency}
\end{figure}

\begin{samepage}
\paragraph{Hard pruning at comparable inference cost.}
On $\pi_0$, the global selectors learn which positions to keep and leave their representations to the frozen backbone. They use the demonstration frames and updates of CLOSURE's final training pass. Across 400 paired starts per suite, CLOSURE gains 22.75 points over K88 (95\% task-bootstrap interval $[16.81,29.25]$), 23.38 over the K88 repeat, and 21.94 over K96 ($[15.88,28.56]$). Full-policy P50 differs by at most 0.26\% (Table~\ref{tab:main-matched-cost}). Gains peak on Long (Figure~\ref{fig:matched-policy-latency}), where both K88 seeds change all 20 audited masks. Neither seed changes any of the 20 audited masks per suite on Spatial or Object (Table~\ref{tab:pi-learned-robustness}).
\par
\end{samepage}

The PCA controls use 100 separate paired starts per suite (Table~\ref{tab:main-matched-cost}). On $\pi_0$, CLOSURE gains 25 points over PCA Hard K88 (95\% interval $[16.75,34.00]$) at a 0.42\% difference in counted matrix FLOPs.

On $\pi_{0.5}$, the gain over Hard K80 is 12.25 points ($[7.25,17.50]$), with 1.35\% more counted FLOPs and 7.47--7.94\,ms more latency (Table~\ref{tab:pi-matched-cost}).

\begin{table}[!t]
  \caption{\textbf{Closed-loop success at comparable cost.} Entries compare CLOSURE and the control on shared starts. The learned and PCA controls use disjoint initial-state cohorts. The last column gives the largest absolute full-policy P50 gap across suites.}
  \label{tab:main-matched-cost}
  \centering\small
  \setlength{\tabcolsep}{2.3pt}
  \begin{tabular}{@{}llrrr@{}}
  \toprule
  Model & Control & Success (\%) & Gain (pp) & Max. gap (ms) \\
  \midrule
  $\pi_0$ & Learned K88 & $89.75$ vs.\ $67.00$ & $+22.75$ & 0.38 \\
  $\pi_0$ & Learned K96 & $89.75$ vs.\ $67.81$ & $+21.94$ & 0.67 \\
  $\pi_0$ & PCA K88 & $90.50$ vs.\ $65.50$ & $+25.00$ & 0.55 \\
  $\pi_{0.5}$ & PCA K80 & $97.50$ vs.\ $85.25$ & $+12.25$ & 7.94 \\
  \bottomrule
  \end{tabular}
\end{table}

\paragraph{Visual access at a fixed full-width budget.}
CLOSURE improves $\pi_0$ mean success by 34.35 points over Hard K64 and by 11.55 points over Hard K128 (Table~\ref{tab:pi-budget}).
On Long, the hardest suite for dense $\pi_0$, CLOSURE succeeds on 387 of 500 episodes, compared with 255 for Hard K128 and 411 for dense.
The paired gain over Hard K128 is 26.4 points (95\% task-bootstrap interval $[10.8,44.2]$ points).
The mean gap to dense is 3.20 points. Three tasks account for 26 of the 38 net losses on Goal (Appendix~\ref{app:pi-timing}).
On $\pi_{0.5}$, CLOSURE achieves 96.30\% mean success, 0.45 points below dense and 2.10 points above Hard K128 (95\% task-bootstrap interval for the latter gain $[0.4,4.0]$ points). The largest gain over Hard K128 is on Long (451 versus 432 successes).
The two K64 methods process 64 full-width states. CLOSURE also projects and updates 448 narrow states. It improves success over Hard K128 while reducing trunk latency on both backbones.

\paragraph{OpenPI pruning baselines.}
On $\pi_0$, VLA-Pruner leads the K64 baselines and VLA-ADP leads the K128 baselines (Table~\ref{tab:main}). On Long, CLOSURE succeeds on 387 of 500 shared starts and VLA-ADP K128 succeeds on 265.
On $\pi_{0.5}$, CLOSURE scores 96.30\%, 3.15 points above DivPrune, the strongest K64 baseline in Table~\ref{tab:main}. Its trunk P50 is 253.03\,ms versus 290.03\,ms for DivPrune on the same observations. VLA-ACL reports a learned $\pi_{0.5}$ selector with prefill-only timing \citep{du2026acl}. Its public code and checkpoints cover OFT. A measured full-policy comparison on $\pi_{0.5}$ remains open.

\begin{table}[!t]
  \caption{\textbf{Fixed-weight interventions on $\pi_0$ Long.} Entries give MAE relative to dense on the five commands selected for execution, using 100 shared first observations. All arms keep the same tensor shapes.}
  \label{tab:content-position}
  \centering\small
  \setlength{\tabcolsep}{3pt}
  \begin{tabular}{@{}lrr@{}}
  \toprule
  Narrow state & Original indices & Shared indices \\
  \midrule
  Independent   & \textbf{0.02021} & 0.02439 \\
  Pooled within tile & 0.02911 & 0.02883 \\
  \bottomrule
  \end{tabular}
\end{table}

\begin{figure}[!t]
  \centering
  \includegraphics[width=\columnwidth]{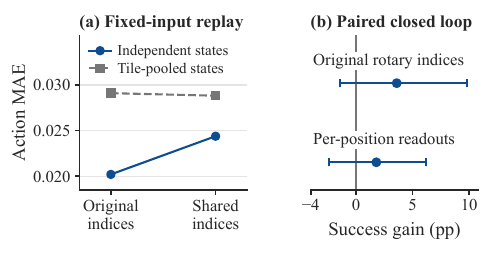}
  \caption{\textbf{Content and position controls on $\pi_0$ Long.} (a) Action MAE against dense on 100 shared observations with the weights fixed. (b) After separate training, original versus shared rotary indices and per-position versus tile-mean update readouts, each over 500 paired starts with 95\% task-bootstrap intervals. All variants keep 448 narrow states.}
  \label{fig:narrow-state-interventions}
\end{figure}

\paragraph{Matched-prefix efficiency.}
Native dense computes on masked third-camera rows. The matched-prefix dense control shares CLOSURE's omission of those rows and runs all 512 active visual positions at native width. Full-policy P50 falls from 337.26 to 259.07\,ms on $\pi_0$ ($1.30\times$) and from 419.87 to 321.47\,ms on $\pi_{0.5}$ ($1.31\times$), averaging across the four suites. Trunk speedups are $1.41\times$ and $1.39\times$ (Table~\ref{tab:pi-prefix-control}). Against native dense, full-policy speedups are $1.64\times$ and $1.52\times$ (Appendix~\ref{app:pi-timing}).

\paragraph{Position-specific states under perturbations.}
On $\pi_0$, CLOSURE and 32 spatial summaries trained with per-position K/V targets both keep 64 full-width positions. At full-policy P50s of 262.74 and 262.06\,ms, respectively, CLOSURE succeeds on 24/35 versus 17/35 paired LIBERO-Plus Long variants \citep{fei2026liberoplus}. A separate learned-pooling model trained with attention readout and action losses succeeds on 78/100 standard Long episodes versus 79/100 for the per-position model under the same training objective (Appendix~\ref{app:pi-timing}). A 500-pair control holds the state count at 448 and estimates a $+3.6$-point gain for original rotary indices (95\% interval $[-1.4,9.8]$; Table~\ref{tab:pi-rotary-position}).

\paragraph{Content and position at fixed state count.}
We intervene on the trained $\pi_0$ Long policy at 100 fixed first observations. All runs use the same weights, 448 narrow slots, inputs and noise. We independently pool states within each tile before each block's projections, or assign the narrow slots a shared rotary index (Table~\ref{tab:content-position}). Pooling increases action error even with original indices. The error increment from shared indices is 0.00446 smaller after pooling (95\% task-bootstrap interval $[0.00060,0.01075]$). In this replay, a position's address matters most when it carries distinct content (Figure~\ref{fig:narrow-state-interventions}a). Both separate closed-loop comparisons have positive estimates and intervals spanning zero (Figure~\ref{fig:narrow-state-interventions}b).

On the same observations, replacing only the narrow-position K/V with tile-summary K/V while holding action-expert queries fixed caused larger relative squared readout errors in blocks 13--17 than in blocks 1--6, even though the original attention mass on narrow positions was lower. This held for all 100 observations at both the first and tenth denoising steps (Figure~\ref{fig:pi-summary-readout}). Attention mass alone thus misses how sensitive a layer's readout can be to aggregation.

\paragraph{Restoring visual access after early pruning.}
We compare two cache interventions on $\pi_0$ Long over 100 paired starts with shared denoising noise and the same learned K88 mask for a given observation. One replaces only the surviving cache entries with their dense counterparts. The other adds teacher K/V at the 424 deleted positions and keeps K88's surviving entries. The latter solves 87/100 starts versus 44/100 for survivor restoration, a net gain of 43 episodes (95\% task-bootstrap interval $[+27,+58]$ percentage points). Early K88 solves 37/100 and matched-prefix dense solves 78/100. The 87/100 score uses teacher K/V at inference as a diagnostic.

\section{Conclusion}

CLOSURE-VLA assigns full-width computation to 64 visual positions and keeps the other 448 accessible through narrow residual states. On OFT, it reaches 96.35\% success with a 1.34$\times$ full-policy speedup over dense. Against matched-prefix dense, the speedups are 1.30$\times$ on $\pi_0$ and 1.31$\times$ on $\pi_{0.5}$. On $\pi_0$, CLOSURE solves 100 more of 400 starts than PCA Hard K88 at similar policy latency. Against native dense, it loses 3.20 points, with the largest loss on Goal. The independent effects of original rotary indices and per-position readout updates on Long success remain uncertain. Transfer depends on the training suite.

\section*{Impact Statement}

Reducing policy latency can make simulation studies faster and lower the compute needed to run manipulation policies. The experiments use LIBERO simulation. Physical deployment requires separate validation of contact behavior, timing margins, and safe handling of failures.

\section*{AI Use Statement}

In this work, we used generative AI tools for literature search, coding
assistance, running experiments, writing assistance, and figure generation.
We manually checked the relevance of papers AI found and summarized.
Coding tasks included adapting evaluation scripts and generating Matplotlib
figures. We tested the code and verified baseline runs under our evaluation
protocol. An example writing prompt was ``Improve the clarity and conciseness
of this paragraph.'' We take responsibility for the final manuscript,
claims, code, and figures, including those produced with AI assistance.

\bibliography{references}
\bibliographystyle{icml2027}

\clearpage
\appendix
\onecolumn

\section{Training and model size}
\label{app:training}

The training data are the modified LIBERO RLDS demonstrations used in the OFT recipe. We split by demonstration episode within each task and sample three observations per episode, covering early, middle, and late execution. When a gripper transition is available, we use a frame immediately before the transition nearest the midpoint for the middle sample. Table~\ref{tab:train} lists the realized counts. To fit the entrance encoder, we collect narrow-position observations from up to 40 task-balanced training trajectories. We apply centered PCA to the concatenated, RMS-scaled block-1 keys and values before RoPE. We fold the native K/V projections, PCA, and per-coordinate standardization into one affine map of the normalized block-0 outputs. We fit the subsequent affine Q/K/V readouts by ridge regression on entrance codes ($\lambda=0.03$ after feature standardization). Targets are pre-RoPE projections of the corresponding dense positions, separately for each layer. The attention-output projection $P$ in Eq.~\eqref{eq:update} is a fixed Gaussian map initialized with seed 91736 and entry variance $1/d$. These coefficients are frozen during residual training.

\begin{table}[!ht]
  \caption{\textbf{Training and development sets for the main configuration.} Observations within the same trajectory form a single split unit.}
  \label{tab:train}
  \centering
  \small
  \begin{tabular}{lrrrrrr}
  \toprule
  & \multicolumn{2}{c}{Training} & \multicolumn{2}{c}{Development} & \multicolumn{2}{c}{Selected checkpoint}\\
  \cmidrule(lr){2-3}\cmidrule(lr){4-5}\cmidrule(l){6-7}
  Suite & Episodes & Observations & Episodes & Observations & Final-stage epoch & Dev MAE\\
  \midrule
  % Generated from data/evidence.json.
Spatial & 389 & 1167 & 43 & 129 & 11 & 0.01676 \\
Object & 411 & 1233 & 43 & 129 & 14 & 0.01808 \\
Goal & 384 & 1152 & 44 & 132 & 14 & 0.01853 \\
Long & 341 & 1023 & 38 & 114 & 10 & 0.02211 \\
 
  \bottomrule
  \end{tabular}
\end{table}

The 30 residual modules contain $30(3r^2+2r)=1{,}482{,}240$ gradient-trained parameters at width 128. The encoder and readouts contain 49.66 million coefficients fitted on demonstrations. The fixed Gaussian projection adds 0.52 million. These coefficients are frozen during residual training. The 51.67 million added values occupy 102.4\,MiB per suite in the deployment files. Readout stages use rollout windows of 1, 4, 8, and 30 updates, with loss evaluated after each update. For shorter windows, the student rolls in to the window start with gradients disabled. We train each of the five stages for 16 epochs with two GPU ranks and eight observations per rank. Each suite presents 81{,}840--98{,}640 training observations across the 80 epochs, with dense teacher states cached once and reused. AdamW uses learning rates $4\times10^{-4}$ in the readout stages and $2\times10^{-4}$ in the joint stage, with gradient clipping at 1. The deployment checkpoint minimizes development-set action MAE among the joint-stage epochs and their initialization.

\begin{table}[!htb]
  \caption{\textbf{OFT training costs per suite.} GPU hours sum the logged time over participating ranks. Affine fitting includes the initial static development check. Residual training includes epoch-end development evaluation. Cache size is the sum of both teacher shards.}
  \label{tab:oft-training-cost}
  \centering\small
  \begin{tabular}{lrrrr}
  \toprule
  Suite & Teacher cache (GiB) & Extraction (GPU h) & Affine fit (GPU h) & Residual training (GPU h) \\
  \midrule
  Spatial & 129.61 & 0.122 & 0.012 & 1.406 \\
  Object & 136.86 & 0.130 & 0.011 & 1.444 \\
  Goal & 127.89 & 0.121 & 0.019 & 1.368 \\
  Long & 113.61 & 0.143 & 0.019 & 2.091 \\
  \bottomrule
  \end{tabular}
\end{table}

For the objective ablation, the two width-128 branches start from the same readout checkpoint. They use the same full-depth unroll, batches in the same order, 16-epoch budget, and minimum development action MAE for checkpoint selection. With teacher states already cached and affine coefficients already fitted, the single-GPU jobs take 1.93 GPU-hours on Spatial and 1.11 on Long. These times cover the shared 64-epoch readout curriculum, both 16-epoch branches, and development evaluation.

For the joint stage write $g_t=(A_S)_{t,\mathrm{grip}}$. Let $s_t=1$ if $(A_T)_{t,\mathrm{grip}}\geq 0.5$ and $s_t=-1$ otherwise. With $\overline{\mathcal{L}}_{\rm read}$ the mean readout loss over supervised blocks and $\|\cdot\|_1$ the entrywise absolute sum, the loss is
\begin{equation}
 \overline{\mathcal{L}}_{\rm read}
 + \frac{\|E\|_1}{56}
 + 0.25\,\frac{1}{24}\sum_{h=1}^8\left\|\sum_{t=1}^{h} E_{t,xyz}\right\|_1
 + 0.05\,\frac{1}{8}\sum_{t=1}^{8}\max\bigl(0,\ 0.05-s_t(g_t-0.5)\bigr).
 \label{eq:joint}
\end{equation}

\section{Detailed latency protocol}
\label{app:timing}

The measured policy interval starts at image and state preprocessing and ends at the postprocessed action chunk. Decoder trunk timing starts after the vision projector and ends before the action head, with routing and selection included inside this interval when applicable. The LLM interval measures the decoder call or the corresponding regression path after multimodal assembly. Each suite uses four clips with one lead-in query and five subsequent observations each. Temporal state resets at clip boundaries. We repeat each clip six times with the methods interleaved and report the 120 post-lead-in measurements per method and suite. We calculate P50 and P90 per suite and then average the four suites. GPU events time the trunk, and full-policy wall time is synchronized with CUDA. The warm timings measure each evaluated implementation, including the released OFT CLOSURE backend with fused narrow-state operations and graph replay. Startup, graph capture, fallback samples and simulation lie outside the warm measurements.

\paragraph{OFT release parity.} For the same Spatial width-128 checkpoint, the reference and released implementations give bitwise-identical selected indices, 56 action-slot hidden states and postprocessed $8\times7$ action chunks on 89 fixed inputs. In 100 paired Spatial episodes, both implementations succeed on the same 99 starts. All 1,304 paired queries on shared observations produce bitwise-identical actions. The released backend records zero prefix or suffix fallback events across all 39,297 queries in the four-suite main evaluation. Table~\ref{tab:ablation} uses the reference implementation to compare independently trained variants.

For paired success intervals, we resample the ten tasks with replacement within each suite, preserving the matching of initial states and all outcomes within a task. The overall interval averages the four suite differences in each of 20,000 bootstrap draws. The ablation intervals use the same procedure on each reported suite.

With adaptive reuse, VLA-Cache achieves 99.00\%, 98.40\%, 97.60\%, and 94.20\% success on Spatial, Object, Goal, and Long, respectively, for an average of 97.30\% over 2,000 episodes. Its trunk and policy latencies are reported in Table~\ref{tab:moretime}.

\begin{table}[!ht]
  \caption{\textbf{Mean inference latency by scope.} Latencies are in milliseconds. Speedups are relative to Dense OFT and averaged over suites.}
  \label{tab:moretime}
  \centering
  \small
  \setlength{\tabcolsep}{4.7pt}
  \begin{tabular}{lrrrrrrr}
  \toprule
  Method & Trunk P50 & Trunk P90 & LLM mean & Policy P50 & Policy P90 & Trunk speedup & Policy speedup\\
  \midrule
  % Generated from data/evidence.json.
Dense OFT & 49.16 & 49.27 & 48.94 & 94.78 & 96.07 & $1.00\times$ & $1.00\times$ \\
\textbf{CLOSURE} & 25.75 & 25.80 & 25.56 & 70.99 & 72.15 & $1.91\times$ & $1.34\times$ \\
VLA-ACL k32 & 24.54 & 24.67 & 23.28 & 69.35 & 70.43 & $2.00\times$ & $1.37\times$ \\
VLA-ACL k64 & 27.60 & 27.74 & 26.35 & 72.47 & 73.86 & $1.78\times$ & $1.31\times$ \\
VLA-Cache & 56.08 & 57.38 & 55.77 & 117.93 & 119.42 & $0.88\times$ & $0.80\times$ \\
VLA-Pruner & 42.05 & 61.05 & 48.19 & 88.18 & 107.01 & $1.17\times$ & $1.07\times$ \\
 
  \bottomrule
  \end{tabular}
\end{table}

\paragraph{OFT K64 pruning ports.}
We reuse the four completed 2,000-episode pruning evaluations on the official OFT checkpoints and initial states. Their Dense reference scores 97.00\%. FastV keeps 64 visual positions after block 0, DivPrune selects them before block 0, and the budgeted SpecPrune-VLA port can prune further after its initial cap. VLA-ADP applies K64 to pruned queries.

To time these ports, we regenerate four six-query Dense clips per suite using the earlier task and initial-state keys. All six methods in Table~\ref{tab:oft-pruning-latency} share the new clips. The first query seeds history. Six interleaved rounds time the next five queries. The trunk interval runs from the vision projector output to the action-head input. We retain the evaluated OFT ports' runtime token audits. VLA-ADP uses its dense path on 318 of 480 timed queries. The four OFT pruning-port speedups in Table~\ref{tab:main} use the Dense measurements from this replay.

\begin{table}[!ht]
  \caption{\textbf{OFT timing replay for the K64 pruning ports.} The averages use 120 warm samples per method and suite on an exclusive A800 at batch size one and BF16.}
  \label{tab:oft-pruning-latency}
  \centering
  \small
  \begin{tabular}{lrrrrr}
  \toprule
  & & \multicolumn{2}{c}{Trunk (ms)} & \multicolumn{2}{c}{Policy (ms)} \\
  \cmidrule(lr){3-4}\cmidrule(lr){5-6}
  Method & Success (\%) & P50 & P90 & P50 & P90 \\
  \midrule
  % Generated from data/oft_pruning_latency.json.
Dense OFT & 96.95 & 49.01 & 49.11 & 94.16 & 94.59 \\
\textbf{CLOSURE} & \textbf{96.35} & \textbf{25.77} & \textbf{25.83} & \textbf{70.47} & \textbf{71.24} \\
FastV K64 & 90.75 & 33.01 & 33.14 & 77.91 & 78.62 \\
DivPrune K64 & 71.80 & 35.39 & 35.51 & 80.31 & 80.72 \\
SpecPrune-VLA K64 & 90.55 & 57.61 & 59.02 & 122.90 & 124.44 \\
VLA-ADP K64\textsuperscript{*} & 89.25 & 48.95 & 49.08 & 93.90 & 94.46 \\
 
  \bottomrule
  \end{tabular}
\end{table}

\section{Inference cost on $\pi_0$ and $\pi_{0.5}$}
\label{app:pi-timing}

\paragraph{Training and using the visual prefix.}
On both flow backbones, the teacher and student receive the same images, instruction, state and initial flow noise. After block 0 the student updates the wide and narrow states through the prefix and places their keys and values at their original visual indices. The frozen action expert reuses this cache throughout ten denoising steps. The narrow states update during prefix construction, once per policy query.

Training matches the student's keys and values to the teacher's at all 512 active visual positions in prefix blocks 1--17. Each squared error is normalized by the corresponding teacher mean square. Blocks 13--17 give keys weight 2 and values weight 3, with unit weights elsewhere. The weighted average enters the objective with coefficient 0.06. We also match the first five seven-channel commands (weight 1), their cumulative XYZ error divided by five (0.35), the full predicted horizon (0.12), and the first five gripper commands (0.12). These terms use smooth L1 in model action space, with transition 0.10 for the full horizon and 0.08 otherwise. The OFT readout objective in Eq.~\eqref{eq:read} applies to the parallel action decoder.

Each reported flow checkpoint uses one sweep of its suite's training frames in the final action-and-cache stage. Spatial, Object, Goal and Long use 372, 634, 976 and 1,901 optimizer steps for $\pi_0$, and 992, 1,268, 976 and 1,901 for $\pi_{0.5}$. We choose between final weights and their exponential moving average by action MAE on held-out demonstrations.

\paragraph{Timing protocol.}

We use 20 shared observations per suite at batch size one and FP32, with two development episodes per task. Each method receives the same camera frames, instruction, proprioception, and flow noise. We interleave the methods for six rounds on an exclusive NVIDIA A800, yielding 120 warm samples per method and suite. The trunk interval starts after prefix embedding and covers visual selection, the prefix decoder, and all ten action-expert denoising steps. The policy interval includes preprocessing and action postprocessing and excludes simulation. Peak allocated memory includes model weights. Matrix FLOPs are counted from the profiled trunk operators and exclude operators without FLOP estimates, such as the selector eigendecomposition. Native Dense runs the original policy, including prefix computation at the masked third-camera positions. CLOSURE and the hard-pruning controls omit those masked positions from the decoder.

We time a fully wide 512-position decoder with the same prefix implementation as CLOSURE in all four suites. Across 160 shared observations, the largest absolute difference between this control and native Dense over the five executed commands is $5.13\times10^{-6}$ in postprocessed action units, with identical gripper signs. One $\pi_0$ Object observation exceeds the $2\times10^{-3}$ threshold over the full predicted horizon, with a difference of $2.46\times10^{-3}$ in the gripper channel at the eleventh predicted command. That command lies beyond the five executed commands. The Object timing includes all observations.

Across suites, mean prefix P50 falls from 129.36 to 51.26\,ms on $\pi_0$ and from 188.90 to 90.60\,ms on $\pi_{0.5}$. The mean expert P50 changes by less than 0.08\,ms on either backbone. Mean full-policy P50 falls from 337.26 to 259.07\,ms and from 419.87 to 321.47\,ms, respectively. Table~\ref{tab:pi-timing} reports peak allocated device memory with model weights included. The expert still reads full-head K/V at all active positions, which limits the measured peak-memory savings.

\begin{table}[!htb]
  \caption{\textbf{Matched-prefix timing across LIBERO.} Each row uses 20 shared observations and 120 warm timings per method. Matched Dense and CLOSURE both process the same 512 active visual positions. The prefix and expert columns give median times for matched Dense / CLOSURE. Times are in ms.}
  \label{tab:pi-prefix-control}
  \centering\small
  \begin{tabular}{@{}lrrrrrr@{}}
  \toprule
  & \multicolumn{4}{c}{Full policy} & \multicolumn{2}{c}{Stage P50} \\
  \cmidrule(lr){2-5}\cmidrule(lr){6-7}
  Suite & Native P50 & Matched P50 / P90 & CLOSURE P50 / P90 & Speedup & Prefix & Expert \\
  \midrule
  % Generated from data/pi_matched_prefix_four_suites.json.
\modelrow{7}{$\pi_0$} \\
Spatial & 424.10 & 335.89 / 337.35 & 257.61 / 259.06 & $1.30\times$ & 129.58 / 51.28 & 137.61 / 137.49 \\
Object & 428.31 & 340.19 / 341.55 & 261.95 / 263.29 & $1.30\times$ & 129.61 / 51.50 & 141.66 / 141.59 \\
Goal & 426.35 & 336.86 / 337.83 & 258.74 / 259.42 & $1.30\times$ & 129.14 / 51.00 & 139.21 / 139.23 \\
Long & 423.62 & 336.11 / 337.18 & 257.97 / 259.35 & $1.30\times$ & 129.09 / 51.26 & 138.13 / 138.01 \\
\midrule
\modelrow{7}{$\pi_{0.5}$} \\
Spatial & 490.64 & 421.78 / 423.86 & 323.58 / 325.35 & $1.30\times$ & 188.85 / 90.60 & 164.32 / 164.48 \\
Object & 484.16 & 415.30 / 417.25 & 317.11 / 319.13 & $1.31\times$ & 188.80 / 90.57 & 158.05 / 158.01 \\
Goal & 489.08 & 420.27 / 422.03 & 321.59 / 323.63 & $1.31\times$ & 188.94 / 90.51 & 162.87 / 162.62 \\
Long & 491.10 & 422.13 / 423.57 & 323.62 / 325.18 & $1.30\times$ & 189.01 / 90.72 & 164.39 / 164.29 \\
 
  \bottomrule
  \end{tabular}
\end{table}

\begin{table}[!ht]
  \caption{\textbf{Visual-budget ablation on $\pi_0$ and $\pi_{0.5}$.} Success rates (\%) use 500 shared initial states per suite. Trunk P50 (ms) is averaged over suites. Bold marks the best compressed result per column and backbone. CLOSURE uses 64 full-width positions and 448 width-128 visual states.}
  \label{tab:pi-budget}
  \centering
  \small
  \setlength{\tabcolsep}{2.8pt}
  \setlength{\arrayrulewidth}{0.25pt}
  \begin{tabular}{@{}lrrrr|rr@{}}
  \toprule
  Method & Spatial & Object & Goal & Long & Average & Trunk P50 \\
  \midrule
  % Generated from the flow-policy accuracy and latency snapshots in data/.
\modelrow{7}{$\pi_0$} \\
Dense & 98.0 & 97.4 & 94.8 & 82.2 & 93.10 & 359.97 \\
Hard K64 & 58.4 & 72.6 & 60.0 & 31.2 & 55.55 & \textbf{186.69} \\
Hard K128 & 84.6 & 95.6 & 82.2 & 51.0 & 78.35 & 199.58 \\
\textbf{CLOSURE} & \textbf{96.4} & \textbf{98.6} & \textbf{87.2} & \textbf{77.4} & \textbf{89.90} & 193.91 \\
\midrule
\modelrow{7}{$\pi_{0.5}$} \\
Dense & 98.2 & 98.8 & 97.8 & 92.2 & 96.75 & 420.05 \\
Hard K64 & 85.2 & 91.4 & 83.6 & 68.8 & 82.25 & \textbf{244.50} \\
Hard K128 & 97.0 & 98.0 & 95.4 & 86.4 & 94.20 & 260.60 \\
\textbf{CLOSURE} & \textbf{98.8} & \textbf{98.8} & \textbf{97.4} & \textbf{90.2} & \textbf{96.30} & 253.03 \\
 
  \bottomrule
  \end{tabular}
\end{table}

\begin{table}[!ht]
  \caption{\textbf{Accuracy and inference cost of the flow-based policies on LIBERO.} Success rates use 2,000 episodes per method. Latency percentiles and matrix FLOPs are averaged over the four suites. Peak memory and FLOPs come from the original profiling run.}
  \label{tab:pi-timing}
  \centering
  \small
  \begin{tabular}{lrrrrrrr}
  \toprule
  & & \multicolumn{2}{c}{Trunk (ms)} & \multicolumn{2}{c}{Policy (ms)} & & \\
  \cmidrule(lr){3-4}\cmidrule(lr){5-6}
  Method & Success (\%) & P50 & P90 & P50 & P90 & Peak (GiB) & Matrix FLOPs (T) \\
  \midrule
  \modelrow{8}{$\pi_0$} \\
  Dense & 93.10 & 359.97 & 362.87 & 427.68 & 431.07 & 12.32 & 3.72 \\
  Hard K64 & 55.55 & 186.69 & 188.87 & 254.37 & 257.01 & 12.22 & 0.86 \\
  Hard K128 & 78.35 & 199.58 & 202.26 & 267.30 & 270.38 & 12.22 & 1.09 \\
  CLOSURE & 89.90 & 193.91 & 196.25 & 261.57 & 264.52 & 12.26 & 0.94 \\
  \midrule
  \modelrow{8}{$\pi_{0.5}$} \\
  % Generated from data/pi05_pruning_latency.json and data/pi_efficiency.json.
Dense & 96.75 & 420.05 & 420.80 & 487.56 & 488.43 & 13.77 & 4.06 \\
Hard K64 & 82.25 & \textbf{244.50} & \textbf{245.31} & \textbf{311.98} & \textbf{313.10} & 13.66 & 1.18 \\
Hard K128 & 94.20 & 260.60 & 261.50 & 328.10 & 329.13 & 13.66 & 1.41 \\
\textbf{CLOSURE} & \textbf{96.30} & 253.03 & 253.75 & 320.55 & 321.40 & 13.70 & 1.25 \\
FastV K64 & 54.95 & 294.27 & 295.17 & 361.79 & 362.78 & \textemdash & \textemdash \\
DivPrune K64 & 93.15 & 290.03 & 290.94 & 357.54 & 358.47 & \textemdash & \textemdash \\
SpecPrune-VLA K64 & 68.10 & 308.59 & 309.59 & 376.09 & 377.24 & \textemdash & \textemdash \\
VLA-ADP K64\textsuperscript{*} & 75.10 & 392.84 & 408.42 & 460.35 & 476.03 & \textemdash & \textemdash \\
 
  \bottomrule
  \end{tabular}
\end{table}

\begin{table}[!htb]
  \caption{\textbf{Hard pruning at comparable cost on the flow backbones.} Paired entries give CLOSURE versus the hard-pruning control. Each suite uses official state indices 0--9 per task (100 paired episodes) and 120 warm timings per method. Success differences and their 95\% task-bootstrap intervals are in percentage points.}
  \label{tab:pi-matched-cost}
  \centering
  \small
  \begin{tabular}{lrrrrr}
  \toprule
  Suite & Successes/100 & Gain (95\% CI) & Matrix FLOPs (T) & Trunk P50 (ms) & Policy P50 (ms) \\
  \midrule
  \modelrow{6}{$\pi_0$ versus Hard K88} \\
  Spatial & 98 vs.\ 71 & $+27$ $[10,47]$ & 0.9447 vs.\ 0.9487 & 196.18 vs.\ 195.66 & 263.74 vs.\ 263.27 \\
  Object & 98 vs.\ 79 & $+19$ $[10,29]$ & 0.9447 vs.\ 0.9487 & 192.71 vs.\ 192.25 & 260.31 vs.\ 259.85 \\
  Goal & 87 vs.\ 70 & $+17$ $[1,36]$ & 0.9447 vs.\ 0.9487 & 191.55 vs.\ 191.35 & 259.24 vs.\ 259.02 \\
  Long & 79 vs.\ 42 & $+37$ $[17,59]$ & 0.9447 vs.\ 0.9487 & 193.75 vs.\ 193.28 & 261.67 vs.\ 261.12 \\
  \midrule
  \modelrow{6}{$\pi_{0.5}$ versus Hard K80} \\
  Spatial & 100 vs.\ 88 & $+12$ $[2,24]$ & 1.2517 vs.\ 1.2350 & 251.69 vs.\ 244.14 & 319.26 vs.\ 311.69 \\
  Object & 100 vs.\ 97 & $+3$ $[0,6]$ & 1.2517 vs.\ 1.2350 & 260.71 vs.\ 253.28 & 329.26 vs.\ 321.80 \\
  Goal & 95 vs.\ 88 & $+7$ $[0,13]$ & 1.2517 vs.\ 1.2350 & 261.15 vs.\ 253.55 & 329.80 vs.\ 322.13 \\
  Long & 95 vs.\ 68 & $+27$ $[13,43]$ & 1.2517 vs.\ 1.2350 & 259.50 vs.\ 251.64 & 327.72 vs.\ 319.78 \\
  \bottomrule
  \end{tabular}
\end{table}

\paragraph{Hard-pruning budget selection.}
On $\pi_0$ Goal and Long, we profile Hard K80, K88, and K96 on 20 observations per suite before comparing success. We select K88 for the closest matrix FLOP count ($+0.42\%$) and use the same budget on Spatial and Object. K88 splits six $4\times4$ tiles per camera into two $2\times4$ tiles each and keeps two spatial-PCA endpoints per tile. K80 uses the same procedure with four splits per camera.

On $\pi_{0.5}$, we measure K80 and K88 on all four suites. We take the root-mean-square of the relative gaps to CLOSURE in counted matrix FLOPs and full-policy P50, giving equal weight to both costs and all suites. K80 scores 1.91\% and K88 scores 1.96\%. K80 uses 1.2350 trillion counted FLOPs and averages 318.85\,ms at full-policy P50. K88 uses 1.2640 trillion and averages 318.02\,ms. We lock K80 across all four suites before running its closed-loop evaluation.

We reuse the CLOSURE rollouts from the main evaluation for the first ten official initial states per task. For each pair we verify the simulator state, first observation, and initial denoising noise. Timing uses the interleaved protocol above. The aggregate gain is 25 points on $\pi_0$ (95\% task-bootstrap interval $[16.75,34.00]$) and 12.25 on $\pi_{0.5}$ ($[7.25,17.50]$), resampling tasks within each suite.

On the matched-cost Goal cohort, CLOSURE improves on five tasks, ties on two, and loses on three. Putting the wine bottle on the rack accounts for eight of its 17 net gains (8/10 versus 0/10). On Long, task-level gains range from zero to ten successes out of ten.
Across all 40 tasks, the numbers with positive, zero, and negative net gains are 28, 9, and 3 for $\pi_0$, and 22, 17, and 1 for $\pi_{0.5}$. Removing the single task with the largest gain from each comparison leaves gains of 23.08 and 10.51 points over the remaining 390 pairs. On $\pi_{0.5}$, Long contributes 27 of the 49 net gains.

\paragraph{Where $\pi_0$ loses success on Goal.}
Across the full 500 paired initial states, Dense succeeds on 474 and CLOSURE on 436. Dense alone succeeds on 52 episodes and CLOSURE alone on 14. Three instructions account for 26 of the 38 net losses. Opening the top drawer and putting the bowl inside drops from 44 to 33 successes out of 50, putting cream cheese in the bowl from 49 to 40, and pushing the plate to the front of the stove from 49 to 43. All 52 Dense-only successes reach the 300-step limit under CLOSURE. The rollout records establish the timeout and leave the failed manipulation phase unresolved. Relative to Hard K128, CLOSURE gains 25 successes overall on Goal. Wine-bottle placement on the rack contributes 35 (36/50 versus 1/50), while the other nine tasks together yield 400/450 versus 410/450.

On all 500 starts, dense completes 275 episodes by control step 100 and 456 by step 200, versus 244 and 426 for CLOSURE. The median query count is 19 for dense and 21 for CLOSURE. Of the 422 starts both methods solve, the median per-pair difference is zero for queries and control steps. The completion-by-step counts include all starts.

\paragraph{Tile-constrained learned pruning on $\pi_0$ Long.}
A two-output patch scorer uses block-0 visual features and pooled instruction features to choose two original positions per tile. It starts from the PCA K88 support. Training uses hard gathers with a within-tile softmax gradient estimator. The selector receives the same 91,245 demonstration frames, teacher actions, noise and 1,901 updates as the final CLOSURE training pass. Its visual K/V targets cover the retained positions. Both methods choose between final weights and their exponential moving average using development action MAE. CLOSURE also uses a prior fit for its narrow projections.
Relative to PCA hard K88, the learned selector gains 14 episodes and loses 14. On 20 fixed observations it replaces an average of 55.7 of the 88 selected positions. CLOSURE alone solves 39 episodes and learned K88 alone solves 2. The paired difference is +37 percentage points (95\% task-bootstrap interval $[17,58]$).
\begin{table}[!htb]
  \caption{\textbf{Tile-constrained learned pruning on $\pi_0$ Long.} Methods share 100 rollout starts. Latency includes selection and uses 120 warm queries per method on the same 20 observations.}
  \label{tab:pi-learned-hard}
  \centering\small
  \begin{tabular}{lrrrr}
  \toprule
  Method & Successes/100 & Matrix FLOPs (T) & Trunk P50 (ms) & Policy P50 (ms) \\
  \midrule
PCA hard K88 & 42 & 0.9487 & \textbf{190.92} & \textbf{258.31} \\
Learned hard K88 & 42 & 0.9489 & 191.66 & 259.04 \\
CLOSURE & \textbf{79} & \textbf{0.9447} & 191.24 & 258.55 \\
  \bottomrule
  \end{tabular}
\end{table}

\paragraph{Global learned pruning at matched full-policy latency.}
The global scorer uses patch features after prefix block 0 and the mean of the valid instruction features. It layer-normalizes each input and projects each to 96 channels. A separate 96-channel linear map transforms the mean projected patch feature of each camera. We sum the three features at each patch and apply a SiLU, a $96{\to}96$ linear layer, a second SiLU, and a scalar output layer initialized to zero. We add a fixed 0.05 score offset on the PCA K88 support. Global top-$K$ selection has no tile or camera quotas. The forward pass gathers the selected positions and physically shortens the visual cache, including the first block's cached keys and values.

For gradients to the scorer, each selected patch has a softmax over the 512 candidate patches. Its logits sum a candidate's score and the cosine similarity of its projected patch feature to the selected patch. Subtracting a detached copy of the softmax leaves the forward gather unchanged. The backbone stays frozen. The selector uses the same dense teacher actions, demonstration frames, and action losses as the CLOSURE final pass. It receives prefix K/V supervision at the retained positions. CLOSURE also uses a prior narrow-pathway fit.

We use 47,611, 60,862, 46,819 and 91,245 frames for Spatial, Object, Goal and Long, with 372, 634, 976 and 1,901 updates, respectively. The global batches are 128, 96, 48 and 48. AdamW uses a peak learning rate of $9\times10^{-6}$, a 30-step warmup and cosine decay to 30\% of peak, with gradient norm clipped at 1. The selector initialization and sampler use seed 7. We select the final or exponentially averaged weights by development action MAE. On these development observations, training reduces MAE on Goal from 0.13436 to 0.11679 and on Long from 0.11988 to 0.10091. It leaves the Spatial and Object development metrics unchanged.

Before evaluating rollouts, we choose $K$ from $\{64,80,88,96,112,128\}$ by the smallest full-policy P50 gap to CLOSURE in each suite. All four suites select K88. We remeasure the trained selector with 120 warm queries per method on the same 20 observations per suite at batch size one on an A800. Timing includes preprocessing, selection and action postprocessing.

The evaluation uses official initial-state indices 10--49 for each task. The PCA controls in Table~\ref{tab:pi-matched-cost} use indices 0--9. For each CLOSURE/K88 pair we verify the simulator snapshot, both camera inputs, proprioception, and initial denoising noise. CLOSURE alone succeeds on 402 of the 1,600 starts, and learned K88 alone on 38. The overall interval resamples tasks within each suite with equal suite weights. Excluding Long, the gain is 17.17 points across the other 1,200 starts.

\begin{table}[!htb]
  \caption{\textbf{Global learned K88 at matched full-policy latency on $\pi_0$.} Differences are CLOSURE minus learned K88 in percentage points, with 95\% task-bootstrap intervals. The last row averages suite-level medians.}
  \label{tab:pi-global-learned}
  \centering\small
  \begin{tabular}{@{}lrrrr@{}}
  \toprule
  & \multicolumn{2}{c}{Paired successes} & & Policy P50 (ms) \\
  \cmidrule(lr){2-3}
  Suite & CLOSURE & Learned K88 & Difference (95\% CI) & CLOSURE / Learned K88 \\
  \midrule
  Spatial & 384/400 & 292/400 & $+23.00$ $[9.50,39.25]$ & 262.40 / 262.02 \\
  Object  & 395/400 & 334/400 & $+15.25$ $[8.50,23.25]$ & 260.30 / 260.31 \\
  Goal    & 349/400 & 296/400 & $+13.25$ $[1.75,27.75]$ & 257.74 / 257.90 \\
  Long    & 308/400 & 150/400 & $+39.50$ $[27.00,52.75]$ & 258.91 / 258.79 \\
  \midrule
  Overall & 1,436/1,600 & 1,072/1,600 & $+22.75$ $[16.81,29.25]$ & 259.84 / 259.76 \\
  \bottomrule
  \end{tabular}
\end{table}

\paragraph{Independent seed and nearby budget.}
We repeat K88 with selector initialization and sampler seed 17, and train K96 with seed 7. In the calibration sweep, K96 lies within 2\% of CLOSURE's full-policy P50 in every suite, while K80 falls outside that band. Both runs preserve the demonstration frames, global batch sizes, and update counts. We evaluate both on the same 1,600 paired starts as the original K88 run. For each trained control, we repeat the same 20-observation, 120-query timing protocol in each suite. The absolute P50 gap is at most 0.40\,ms for the K88 repeat and 0.67\,ms for K96.

On the 20 shared observations in each suite, both K88 seeds keep their initial masks on Spatial and Object. K96 keeps the same 88 PCA positions in these two suites and replaces its eight additional positions on every audited observation. On Goal, K96 replaces 8.2 positions on average relative to its own initialization, and on Long it replaces 45.7. These checks use the same selector checkpoints as the rollouts.

On Object, the K96 control increases successes from 334 to 362 out of 400, and CLOSURE reaches 395. The CLOSURE gain over K96 is 8.25 points there, with a 95\% task-bootstrap interval of $[3.75,15.00]$. Taking the largest learned-pruning success count in each suite across the three runs gives 1,104 successes in total. This descriptive comparison leaves a 20.75-point gap to CLOSURE.

\paragraph{Learning from actual hard masks.}
In a separate development test, we train a K88 selector from action errors measured after hard removal. Eight proposals replace one or four positions within a camera, using similarity to instruction keys or deviation from the camera's mean value vector. Keeping the PCA mask is a ninth option. The scorer predicts improvement over that mask, with its acceptance threshold chosen on separate training demonstrations. We collect two observations per demonstration from 96 Spatial and 256 Object trajectories. On Spatial, development MAE falls from 0.13980 to 0.12381 on 48 observations. On Object, an initial 96-trajectory fit keeps all masks unchanged. The larger fit lowers MAE from 0.15369 to 0.14098 on 81 observations from development trajectories outside the initial pilot. These numbers use the first five commands in model action space. The K88 and K96 rollout tables use the earlier global scorer.

\begin{table}[!htb]
  \caption{\textbf{Seed and budget sensitivity of the learned hard-pruning control on $\pi_0$.} The same starts are used across both comparisons. The gain is CLOSURE minus the respective learned control in percentage points with 95\% task-bootstrap intervals.}
  \label{tab:pi-learned-robustness}
  \centering\small
  \begin{tabular}{@{}lrrrrr@{}}
  \toprule
  & & \multicolumn{2}{c}{K88, seed 17} & \multicolumn{2}{c}{K96, seed 7} \\
  \cmidrule(lr){3-4}\cmidrule(lr){5-6}
  Suite & CLOSURE & Successes & Gain (95\% CI) & Successes & Gain (95\% CI) \\
  \midrule
  % Generated from data/pi0_learned_robustness.json.
Spatial & 384/400 & 286/400 & $+24.50$ $[11.75,39.75]$ & 288/400 & $+24.00$ $[12.75,38.25]$ \\
Object & 395/400 & 334/400 & $+15.25$ $[8.50,23.25]$ & 362/400 & $+8.25$ $[3.75,15.00]$ \\
Goal & 349/400 & 288/400 & $+15.25$ $[3.25,30.25]$ & 286/400 & $+15.75$ $[3.50,31.00]$ \\
Long & 308/400 & 154/400 & $+38.50$ $[24.75,54.00]$ & 149/400 & $+39.75$ $[25.00,55.50]$ \\
\midrule
Overall & 1,436/1,600 & 1,062/1,600 & $+23.38$ $[17.19,30.12]$ & 1,085/1,600 & $+21.94$ $[15.88,28.56]$ \\
 
  \bottomrule
  \end{tabular}
\end{table}

\paragraph{Position-specific states versus learned spatial summaries on $\pi_0$.}
Both methods keep the same 64 full-width positions after the first prefix block. The summary model averages the remaining 14 narrow states per $4\times4$ tile into one 128-dimensional state, for 32 summaries across the two cameras. It uses the original position of the narrow patch nearest the tile center, and adds $\log 14$ to its key logits in the prefix and action expert to account for the merged positions. Each summary has learned projections and residual updates. Both models use the same initialization, 341 Long demonstration trajectories (91,245 frames), 1,901 updates with the same action and K/V distillation objectives, and the same development-set checkpoint selection rule. For summary-model training, each tile's summary K/V is compared with the teacher K/V at each of its 14 narrow positions.

The standard Long evaluation reuses ten official initial states per task. The LIBERO-Plus test uses 35 prespecified Long variants across ten base tasks, with five variants per perturbation category and state 0 for each. Both policies are trained on standard LIBERO. For each pair, the physical start, first input and denoising noise are shared. In the Plus sample, CLOSURE alone succeeds on seven variants and the summary model alone on zero. The gains include two successes each for camera viewpoint, object layout, and language perturbations, and one for robot initialization. The standard Long comparison has 12 CLOSURE-only successes and seven summary-only successes. We resample tasks for the standard Long interval and base tasks for the Plus interval.

\begin{table}[!htb]
  \caption{\textbf{Per-position states versus learned summaries on $\pi_0$ Long.} Success counts come from paired rollouts. Matched latency uses 20 shared observations and 120 warm queries per method at batch one on an exclusive A800. Full-policy timing includes preprocessing and action postprocessing.}
  \label{tab:pi-spatial-summaries}
  \centering\small
  \begin{tabular}{@{}lrrrr@{}}
  \toprule
  Method & LIBERO Long & LIBERO-Plus Long & Trunk P50 (ms) & Policy P50 (ms) \\
  \midrule
  CLOSURE (448 narrow states) & \textbf{79/100} & \textbf{24/35} & 195.24 & 262.74 \\
  32 learned summaries & 74/100 & 17/35 & \textbf{194.42} & \textbf{262.06} \\
  \bottomrule
  \end{tabular}
\end{table}

The summary-to-CLOSURE policy P50 ratio has a 95\% observation-bootstrap interval of $[0.9967,0.9981]$, within the prespecified $[0.98,1.02]$ latency band. Profiled trunk matrix FLOPs are 0.94425 trillion for CLOSURE and 0.86738 trillion for summaries. On the Plus first observations, the summary model has slightly lower executed-command MAE relative to Dense (0.02975 versus 0.03019). Its lower closed-loop success shows the importance of evaluating the full rollout.

We also train a summary model with learned pooling and a per-position model using the same attention readout and action supervision. Both use the same Long training split, 1,901 updates and development selection rule. The readout target substitutes dense K/V at the narrow positions while holding the student's queries and wide K/V fixed. On the same 100 Long starts, the summary and retrained per-position model succeed on 78 and 79 episodes, respectively. The per-position gain is 1 point (95\% task-bootstrap interval $[-7,10]$). Released CLOSURE also succeeds on 79 episodes (gain of 1 point over the summary, interval $[-5,7]$). Policy P50 is 264.17\,ms for the summary and 264.67\,ms for released CLOSURE in this timing run.

\paragraph{Replay protocol for content and position.}
Table~\ref{tab:content-position} uses the first observations from state indices $10,14,\ldots,46$ of each Long task. Pooling averages and broadcasts the 14 narrow states in each tile before Q/K/V projection at each block. Sharing indices assigns each narrow slot the original index of the narrow patch closest to the tile center. On a separate set of 114 held-out demonstration observations from 38 trajectories, the penalty for sharing indices is 0.00781 smaller after pooling (95\% trajectory-bootstrap interval $[0.00269,0.01347]$). On the simulator inputs, permuting indices without pooling raises MAE to 0.02533, with increases on nine of ten tasks. These fixed-weight replays probe how the trained model uses position-specific content.

\paragraph{Layer sensitivity to tile-summary K/V.}
At each tested expert block, we broadcast the K/V of each tile's summary to its original narrow slots, separately at denoising steps 1 and 10. The summary cache is computed with the CLOSURE weights and no further fitting. We fix the original expert queries, remaining keys and values, and attention mask, and evaluate the five action queries corresponding to the commands executed before replanning. We divide the squared change in attention output by the squared norm of the original output, floored at $10^{-12}$. Attention mass is measured before substitution, averaged over these queries and heads. The expert continues from the original output.

For each observation, we take the median over zero-indexed blocks 1--6 and 13--17. Across the 100 observations, the early and late medians of narrow attention mass are 69.3\% and 25.4\% at denoising step 1 and 41.7\% and 22.1\% at step 10. Relative squared readout errors are 0.0443 and 0.1220 at step 1, and 0.0061 and 0.0420 at step 10. The error is normalized separately at each layer. This diagnostic measures local sensitivity under fixed queries. Separately trained summaries can adapt their queries and cache, as in the closed-loop comparison above.

\begin{figure}[!htbp]
  \centering
  \includegraphics[width=.54\linewidth]{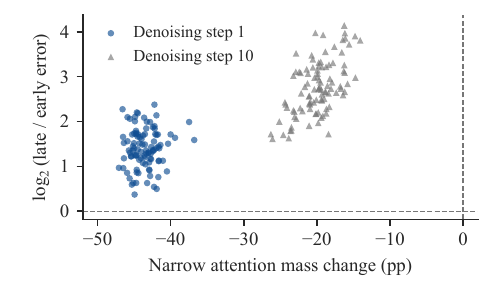}
  \caption{\textbf{Tile-summary K/V substitution on $\pi_0$ Long.} Each marker compares the late and early block medians for one of 100 shared first observations. At both denoising steps, original narrow-position attention mass falls with depth while relative squared readout error under substitution rises.}
  \label{fig:pi-summary-readout}
\end{figure}

\paragraph{Rotary position ablation at fixed state count.}
We train two narrow pathways for frozen $\pi_0$ on Long, with the same 64 full-width positions and 448 independently updated, 128-dimensional narrow states. The shared-position model uses one rotary index per $4\times4$ tile for its narrow queries and keys after the first prefix block. Both models start from the same checkpoint and use the same 91,245 demonstration frames, 1,901 updates, distillation losses, and checkpoint selection rule. Each rollout pair shares the simulator start, first policy input, and initial denoising noise. After the first ten official starts per task, we evaluate the remaining 40 with the same weights.

\begin{table}[!htb]
  \caption{\textbf{Rotary position ablation on $\pi_0$ LIBERO Long.} Success counts use paired rollouts. Differences are original minus shared, in percentage points, with 95\% task-bootstrap intervals.}
  \label{tab:pi-rotary-position}
  \centering\small
  \begin{tabular}{@{}lrrr@{}}
  \toprule
  Cohort & Original positions & Shared within tile & Difference (95\% CI) \\
  \midrule
  First 100 & 75/100 & 71/100 & $+4.0$ $[-4.0,13.0]$ \\
  Remaining 400 & 314/400 & 300/400 & $+3.5$ $[-1.25,9.25]$ \\
  All 500 & 389/500 & 371/500 & $+3.6$ $[-1.4,9.8]$ \\
  \bottomrule
  \end{tabular}
\end{table}

Across all 500 starts, the original-position model alone succeeds on 48 and the shared-position model alone on 30. Tasks 2 and 4 contribute 21 net successes, and the other eight tasks sum to a net loss of three. The overall estimate favors original positions, with a confidence interval that includes zero (Table~\ref{tab:pi-rotary-position}).

\paragraph{Per-position versus tile-mean update readouts.}
Both $\pi_0$ Long models retain 64 full-width positions and 448 narrow states at width 128, with the original rotary indices and separate Q/K/V at every position. In the tile-mean arm, the input to the narrow residual update is the mean attention readout over the 14 narrow positions in that tile. Each update still receives its own narrow state. Both arms use the same initialization, 91,245 training frames, 1,901 updates, and development selection rule.
Across 500 paired starts, the per-position and tile-mean arms succeed on 387 and 378, respectively. The first 100 starts yield 78 versus 74 successes, and the remaining 400 yield 309 versus 304. There are 43 per-position-only and 34 tile-mean-only successes. The overall difference is $+1.8$ points (95\% task-bootstrap interval $[-2.4,6.2]$). The interval leaves the independent benefit of position-specific update readouts unresolved.

\paragraph{Narrow-width sensitivity on $\pi_0$.}
With the same 64-wide-position budget, training data and update budget, reducing the narrow width to 64 yields 83/100 successes on Goal and 76/100 on Long. Relative to width 128, the paired differences are $-4$ points on Goal (95\% task-bootstrap interval $[-12,3]$) and $-3$ points on Long ($[-11,4]$). These comparisons leave the size of any width effect uncertain.

\paragraph{Where the action expert needs narrow context.}
We trace an earlier $\pi_0$ CLOSURE checkpoint on two Spatial cabinet tasks.
We take 42 fixed observations from 14 paired episodes in which dense succeeds and CLOSURE fails, with observations at initialization, at the first sustained departure, and before lifting. These episodes came from the earlier Spatial-100 evaluation. The diagnostic informed the later cache weighting at blocks 13--17. Residual training and checkpoint selection used separate demonstration splits. The full Spatial score includes starts used during development.
For each replay, we replace only the narrow-position keys and values at selected layers in the action expert's prefix cache with dense values from the same input.
We hold the remaining cache, robot state, and integration noise fixed and measure the mean absolute difference from dense over the first five postprocessed commands.
Replacing the late cache entries reduces pre-lift error from 0.0577 to 0.0166. Early and middle replacements leave errors near 0.055 (Table~\ref{tab:pi-cache}).
Replacing the narrow wrist-camera entries across layers reduces pre-lift error to 0.0254, compared with 0.0458 for the corresponding front-camera replacement.
These fixed-input interventions identify separate late-layer and wrist-view effects on action error in the selected failures, using dense K/V as a diagnostic reference. Prior work uses interface interventions to locate layers that condition the flow action expert \citep{swann2026causal}.

\begin{table}[!ht]
  \caption{\textbf{Narrow-cache interventions in $\pi_0$.}
  Action MAE relative to dense on two Spatial cabinet tasks. Each phase has 14 observations. Block indices are zero-based.}
  \label{tab:pi-cache}
  \centering
  \small
  \setlength{\tabcolsep}{3.6pt}
  \begin{tabular}{@{}lrrr@{}}
  \toprule
  Dense K/V replacement & Initial & Departure & Pre-lift \\
  \midrule
  None & 0.0348 & 0.0452 & 0.0577 \\
  Blocks 1--6 & 0.0334 & 0.0444 & 0.0546 \\
  Blocks 7--12 & 0.0303 & 0.0416 & 0.0542 \\
  Blocks 13--17 & 0.0161 & 0.0125 & 0.0166 \\
  All narrow positions & 0.0172 & 0.0093 & 0.0123 \\
  \bottomrule
  \end{tabular}
\end{table}

\paragraph{Pruning baselines on $\pi_0$.}
We evaluate OpenPI ports of FastV, DivPrune, SpecPrune-VLA, and VLA-ADP at K64 and K128 \citep{chen2024fastv,alvar2025divprune,wang2025specprune,pei2025adp}. Each port shares all 2,000 initial simulator states, first observations, and first-query noise with CLOSURE. The budget counts both cameras. DivPrune uses $K$ visual K/V positions in each prefix block. FastV and SpecPrune-VLA retain all 512 positions in block 0 and use $K$ from block 1. At K128, SpecPrune-VLA can reduce the cache to 118 positions in later blocks. VLA-ADP uses the dense path on 44.0\% of K64 queries and 47.1\% of K128 queries. The action expert runs ten denoising steps in all four ports.

\IfFileExists{tables/pi0_pruning_timing.tex}{
For Table~\ref{tab:pi0-pruning-replay}, we interleave the eight pruning configurations with Dense and CLOSURE on the original 20 timing observations per suite. The replay reconstructs SpecPrune-VLA history and the VLA-ADP motion gate from preceding demonstration observations and commands. Each VLA-ADP budget uses the dense route in 258 of 480 timed queries. Each method uses 120 warm timings per suite on an exclusive A800 at batch one in FP32. The timing adapter matches the rollout actions, indices and cache lengths at the checked observations. Trunk timing starts after visual embedding and includes selection and ten expert steps. Full-policy latency includes input transforms and action postprocessing. The original profiling session in Table~\ref{tab:pi-timing} supplies the FLOP and memory measurements.

\begin{table}[!htb]
  \caption{\textbf{Matched timing replay for $\pi_0$ pruning ports.} Success rates are the four-suite averages. Latencies are suite-level P50 and P90 averaged across suites, in milliseconds. \textsuperscript{*}The ADP motion gate also uses dense queries.}
  \label{tab:pi0-pruning-replay}
  \centering\small
  \setlength{\tabcolsep}{3pt}
  \begin{tabular}{@{}lrrrrr@{}}
  \toprule
  & & \multicolumn{2}{c}{Decoder trunk} & \multicolumn{2}{c}{Full policy} \\
  \cmidrule(lr){3-4}\cmidrule(lr){5-6}
  Method & Success (\%) & P50 & P90 & P50 & P90 \\
  \midrule
  % Generated from data/pi0_pruning_latency.json.
Dense & 93.10 & 359.90 & 362.57 & 428.00 & 430.96 \\
\textbf{CLOSURE} & \textbf{89.90} & \textbf{194.00} & \textbf{196.33} & \textbf{262.04} & \textbf{264.63} \\
FastV K64 & 47.55 & 239.83 & 242.39 & 307.91 & 310.74 \\
DivPrune K64 & 58.15 & 236.76 & 239.33 & 304.81 & 307.57 \\
SpecPrune-VLA K64 & 56.30 & 256.52 & 259.65 & 324.62 & 327.97 \\
VLA-ADP K64\textsuperscript{*} & 56.70 & 317.74 & 333.94 & 385.55 & 402.24 \\
FastV K128 & 70.30 & 253.82 & 256.28 & 321.90 & 324.71 \\
DivPrune K128 & 72.15 & 254.25 & 256.99 & 322.34 & 325.40 \\
SpecPrune-VLA K128 & 71.55 & 268.10 & 271.13 & 336.19 & 339.36 \\
VLA-ADP K128\textsuperscript{*} & 78.05 & 319.56 & 334.33 & 387.34 & 402.60 \\
 
  \bottomrule
  \end{tabular}
\end{table}
}{}

\paragraph{Pruning baselines on $\pi_{0.5}$.}
Table~\ref{tab:main} reports OpenPI adaptations of FastV, DivPrune, SpecPrune-VLA, and VLA-ADP at target K64 \citep{chen2024fastv,alvar2025divprune,wang2025specprune,pei2025adp}. The separate run shares all 2,000 simulator starts, first inputs, and first-query noise with the CLOSURE evaluation. Its Dense run scores 97.05\%, compared with 96.75\% for the displayed Dense run. In the rollout logs, DivPrune uses 64 visual positions in all 18 prefix blocks. FastV and SpecPrune-VLA use 512 in block 0 and 64 in subsequent blocks. VLA-ADP's motion gate uses 512 visual positions on 46.8\% of queries and 64 on the rest.

We time all eight $\pi_{0.5}$ methods together on the original 20 observations per suite. We reconstruct the motion gate and SpecPrune-VLA history from the preceding demonstration frames, actions, and poses. The timing replay runs VLA-ADP's dense path on 258 of 480 timed queries. Replay setup precedes timing. The timed pruning ports reproduce the audited action outputs and token selections after removing audit-only synchronization.

\IfFileExists{tables/openpi_pruner_timing.tex}{
\begin{table}[!htb]
  \caption{\textbf{VLA-Pruner K64 timing on OpenPI.} Latencies in milliseconds are suite-level percentiles averaged across four suites. Policy speedups use the same-session Dense replay.}
  \label{tab:openpi-pruner-replay}
  \centering\small
  \setlength{\tabcolsep}{3pt}
  \begin{tabular}{@{}lrrrrr@{}}
  \toprule
  & \multicolumn{2}{c}{Decoder trunk} & \multicolumn{2}{c}{Full policy} & Policy \\
  \cmidrule(lr){2-3}\cmidrule(lr){4-5}
  Method & P50 & P90 & P50 & P90 & Speedup \\
  \midrule
  % Generated from data/openpi_pruner_latency.json.
\modelrow{6}{$\pi_0$} \\
Dense & 359.51 & 361.78 & 427.91 & 430.26 & $1.00\times$ \\
CLOSURE & \textbf{193.00} & \textbf{195.05} & \textbf{261.42} & \textbf{263.53} & \textbf{1.64}$\times$ \\
VLA-Pruner K64 & 249.95 & 274.82 & 318.32 & 343.41 & $1.34\times$ \\
\midrule
\modelrow{6}{$\pi_{0.5}$} \\
Dense & 425.74 & 428.38 & 493.77 & 496.58 & $1.00\times$ \\
CLOSURE & \textbf{258.43} & \textbf{260.90} & \textbf{326.56} & \textbf{329.10} & \textbf{1.51}$\times$ \\
VLA-Pruner K64 & 312.62 & 343.62 & 380.70 & 411.85 & $1.30\times$ \\
 
  \bottomrule
  \end{tabular}
\end{table}
}{}

\paragraph{Sensitivity to the hard-pruning budget.}
Moving from 64 to 128 kept positions increases success by 19.8--26.2 points on $\pi_0$ and 6.6--17.6 points on $\pi_{0.5}$. The corresponding changes on OFT range from $-1.0$ to $+10.6$ points (Appendix~\ref{app:oft-ablation}).

\section{Transfer of the narrow pathway across LIBERO suites}

We freeze the $\pi_{0.5}$ backbone and use each suite's fitted narrow pathway on the other three suites without target-suite adaptation. All sources use the same official state indices $2,7,\ldots,47$ per task, 100 starts per target. We reuse the target-suite rollout's initial simulator state, camera frames, proprioception, and action noise. The diagonal of Table~\ref{tab:suite-transfer} comes from the full evaluation of the target-trained policy. On Long, this subset gives 90/100. The indices 0--9 in Table~\ref{tab:pi-matched-cost} give 95/100 from the same checkpoint and full evaluation, with 20 starts shared across the two subsets.

The Spatial-trained pathway matches the Object- and Long-trained controls in this cohort. On Long, each pathway uniquely solves six episodes, giving a paired difference of zero points (95\% task-bootstrap interval $[-5,5]$). The Object-trained pathway loses nine successes on Long. These tests cover 100 initial states per target within the LIBERO task distribution. The spread across training suites shows that transfer depends on the source.

\begin{table}[!ht]
  \caption{\textbf{Cross-suite transfer of the $\pi_{0.5}$ narrow pathway.} Each entry counts successes out of 100 paired trials. Bold entries use the target suite's training data.}
  \label{tab:suite-transfer}
  \centering
  \small
  \begin{tabular}{lrrrr}
  \toprule
  Training suite & Spatial & Object & Goal & Long \\
  \midrule
  Spatial & \textbf{100} & 100 & 94 & 90 \\
  Object  & 95 & \textbf{100} & 94 & 81 \\
  Goal    & 96 & 98 & \textbf{98} & 87 \\
  Long    & 95 & 98 & 94 & \textbf{90} \\
  \bottomrule
  \end{tabular}
\end{table}

\section{VLA-ACL action-window audit}
\label{app:acl_slots}

The released k32 configuration retains 64 visual positions across the two views. It averages 93.25\% success and 24.54\,ms trunk P50 (Tables~\ref{tab:acl-alignment} and \ref{tab:moretime}). Relative to k32, CLOSURE gains 3.10 points in average success and takes 1.21\,ms more at trunk P50.

The official VLA-ACL regression wrapper reads 56 consecutive hidden states starting one position before the native OFT action window. Its first input is the final prompt position and its last input is action slot 55. The main comparisons use the official wrapper. In the 40 fixed observations of Figure~\ref{fig:motivation}, we recompute the actions with the OFT window on the same ACL hidden states and with the same patch selection and action head. The mean absolute differences between the two unnormalized action chunks are 0.0029 for k32 and 0.0028 for k64. Each configuration matches the discrete gripper command on all 320 steps.

We also shift the window to the native OFT slots and rerun both ACL budgets on the same 500 initial states per suite. Table~\ref{tab:acl-alignment} shows both sets of results. The shift changes average success by $-0.20$ percentage points at k32 and $+0.15$ points at k64. The aligned k64 reaches 96.40\% and CLOSURE reaches 96.35\%, which are similar point estimates. The latency comparison is against released ACL. Initial-state and proprioception hashes match throughout. First-frame camera pixels can vary across independently rendered runs, so the rollout comparison includes that variation.

\begin{table}[!ht]
  \caption{\textbf{ACL action-slot alignment.} Suite columns count successes out of 500. The aligned variant changes only the action readout window.}
  \label{tab:acl-alignment}
  \centering
  \small
  \begin{tabular}{lrrrrr}
  \toprule
  Configuration & Spatial & Object & Goal & Long & Average (\%) \\
  \midrule
  Official k32 & 491 & 439 & 490 & 445 & 93.25 \\
  Aligned k32  & 494 & 436 & 490 & 441 & 93.05 \\
  Official k64 & 494 & 483 & 479 & 469 & 96.25 \\
  Aligned k64  & 492 & 485 & 482 & 469 & 96.40 \\
  \bottomrule
  \end{tabular}
\end{table}

\section{Wrist-camera occlusion on $\pi_{0.5}$}

On the same 100 Long initial states as the transfer study, we mask the central $56\times56$ region of the $224\times224$ wrist image at every policy query. Under this mask, CLOSURE succeeds on 92 episodes against 55 for Hard K64 and 80 for Hard K128. Dense succeeds on 95. The corresponding clean counts are 90, 59, 86, and 90, respectively. CLOSURE's change from clean to occluded is $+2$ points with a 95\% task-bootstrap interval of $[-3,8]$ points. The comparison under occlusion is specific to this mask and cohort.

\section{OpenVLA-OFT rollout examples}

\begin{figure}[!ht]
  \centering
  \includegraphics[width=\textwidth]{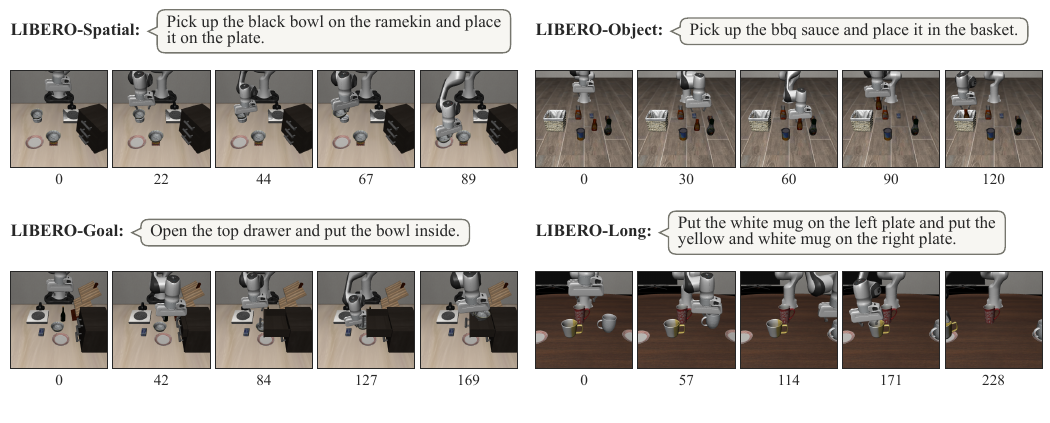}
  \caption{\textbf{Example CLOSURE rollouts across the four LIBERO suites.}
  Each panel shows one successful simulator trajectory recorded with the released policy from an official initial state. The numbers below the main-camera frames are control steps after the initial settling period.}
  \label{fig:rollouts}
\end{figure}

\section{Sensitivity to full-width position selection}
\label{app:selector}

We compare four selectors on OFT Long at fixed budgets of 64 full-width positions and 448 width-128 states. All selectors allocate two full-width positions per $4\times4$ tile in each camera. Uniform uses the same two offsets in each tile, stratified random uses an observation-specific deterministic draw, and action attention selects the two highest-weight keys under Block 1 action-slot queries. We refit the same CLOSURE architecture for each selector on the same 1,023 training observations, with an identical training schedule and 114 development observations for checkpoint selection.

PCA and action attention each succeed on 96 of 100 shared initial states. Their wide sets overlap by 16.0 of 64 positions on average across the fitting and development observations. Each uniquely solves three of the 100 evaluation episodes. Uniform and stratified random lose 18 and 14 net successes relative to PCA. Under the same width budgets and training schedule, the input-dependent selectors outperform these two controls on OFT Long and identify substantially different wide sets.

\begin{table}[!ht]
  \caption{\textbf{Selection under fixed width budgets on OFT Long.} Overlap is the mean number of full-width positions shared with PCA over 1,137 fitting and development observations. Intervals resample tasks and preserve rollout pairs.}
  \label{tab:selectors}
  \centering
  \small
  \begin{tabular}{lrrr}
  \toprule
  Selector & Successes / 100 & Change vs.\ PCA (pp), 95\% CI & Overlap / 64 \\
  \midrule
  Spatial PCA       & 96 & Reference           & 64.0 \\
  Uniform grid      & 78 & $-18\ [-31,-7]$      & 1.8  \\
  Stratified random & 82 & $-14\ [-24,-6]$      & 8.0  \\
  Action attention  & 96 & $0\ [-6,6]$         & 16.0 \\
  \bottomrule
  \end{tabular}
\end{table}

\section{Visual-attention coverage across execution phases}

\begin{figure}[!ht]
  \centering
  \includegraphics[width=\textwidth]{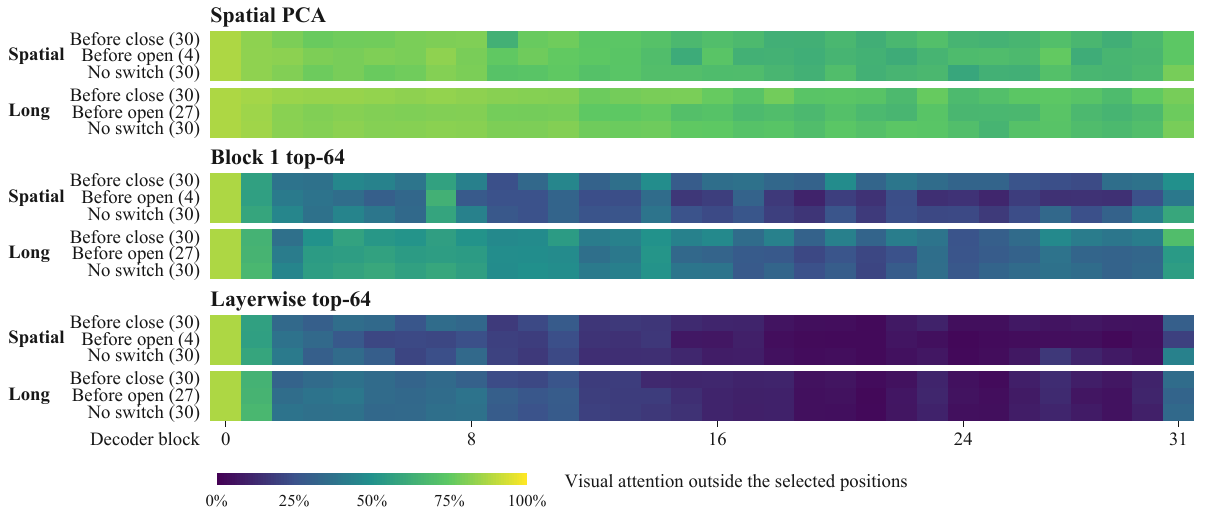}
  \caption{\textbf{Visual attention beyond 64 selected positions across phases.} Each cell shows the fraction of action-to-visual attention outside the selected set, averaged over the observations indicated in parentheses. All panels use the same scale. The PCA and Block 1 sets are fixed within each observation. The layerwise set is recomputed at each block.}
  \label{fig:phase-attention}
\end{figure}

We replay 30 Dense OFT episodes per suite (three per task) on Spatial and Long. From each episode, we select the first predicted chunk containing a closing command, the first chunk containing an opening command after the first close, and the middle eligible chunk without a gripper switch. We retain the available phases from every episode. Figure~\ref{fig:phase-attention} reports the mean fraction of visual attention outside each selected set across the native action slots.

At the last block, the fraction outside the fixed PCA set ranges from 74.5\% to 79.2\% across the six suite--phase groups. The set selected by Block 1 action attention leaves 70.1\% of the last-block visual attention uncovered before closing on Long, compared with 54.0\% before opening. Re-selecting the top 64 at the last block leaves 35.2\% uncovered before closing on Long. These measurements quantify how coverage shifts across depth and execution phase. Spatial has four opening observations, so its opening estimate is descriptive.

For one fixed query and attention head, let $m_D\in(0,1)$ be the softmax mass on positions to be removed, and let $\mu_D$ and $\mu_R$ be the value means under probabilities renormalized within the removed and retained groups. The retained group includes nonvisual positions. Ordinary deletion renormalizes the retained probabilities, giving $o_{\mathrm{full}}-o_{\mathrm{drop}}=m_D(\mu_D-\mu_R)$. This identity applies to fixed Q/K/V before output projection. Our OFT hard-pruning controls use visual-logit compensation, for which the retained probabilities can also change relative to one another.

\section{OpenVLA-OFT mechanism and training ablations}
\label{app:oft-ablation}

We use the first ten official initial states per task on Spatial and Long, for 100 episodes per suite. Static-128 keeps the entrance codes fixed across blocks and uses each block's fitted Q/K/V readouts. Dynamic-128 uses the same selector, encoder, readouts, and action interface, with learned residual updates between blocks. Hard K64 uses the same selector and original position IDs for the 64 full-width patches on matched observations. It drops the other 448 positions, slices the native mask to the surviving rows and columns, and adds $\log(512/64)$ to their visual-key logits. Hard K128 retains two representatives in each $2\times4$ group with the analogous bias.

\begin{table}[!ht]
  \caption{\textbf{Paired closed-loop ablations on OpenVLA-OFT.} Each column uses the same 100 initial states across all variants.}
  \label{tab:ablation}
  \centering
  \small
  \begin{tabular}{lrr}
  \toprule
  Method & Spatial & Long\\
  \midrule
  % Generated from data/evidence.json.
Hard K64 & 97/100 & 91/100 \\
Hard K128 & 99/100 & 95/100 \\
Static-128 & 100/100 & 83/100 \\
Dynamic-128 (readout) & 98/100 & 90/100 \\
Dynamic-128 (+ action) & 99/100 & 96/100 \\
Dynamic-64 (+ action) & 100/100 & 97/100 \\
 
  \bottomrule
  \end{tabular}
\end{table}

\paragraph{Visual access at a fixed full-width budget.}
We replay fixed observations from 30 dense trajectories per suite. Hard K64 and Dynamic-128 use the same inputs and the same 64 wide positions on each observation. Keeping the other positions as learned narrow states reduces action MAE relative to the dense teacher from 0.02937 to 0.02023 on Spatial and from 0.03551 to 0.02236 on Long. In closed loop on Long, Hard K64 succeeds on 91 episodes and Dynamic-128 on 96 (paired difference $+5$ points, 95\% task-bootstrap interval $[-2,12]$ points). Hard K128 produces lower action MAE on Spatial and Long (0.01681 and 0.01603), and succeeds on 95 Long episodes (Dynamic-128 minus Hard K128 $+1$ point, interval $[-5,7]$ points).

\begin{figure}[!ht]
  \centering
  \includegraphics[width=\textwidth]{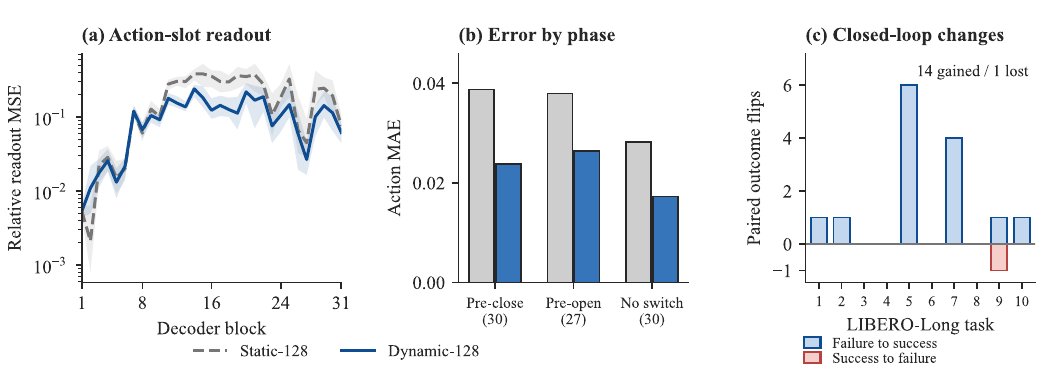}
  \caption{\textbf{Static and jointly trained narrow pathways on Long.} Dynamic-128 in all panels uses both readout and action supervision. (a) Median and interquartile range of Eq.~\eqref{eq:read} on 87 fixed observations, restricted to the 56 action slots. (b) Action MAE by gripper phase, with sample counts in parentheses. (c) Paired closed-loop outcomes for the same two variants.}
  \label{fig:diagnostics}
\end{figure}

\begin{figure}[!ht]
  \centering
  \includegraphics[width=.87\textwidth]{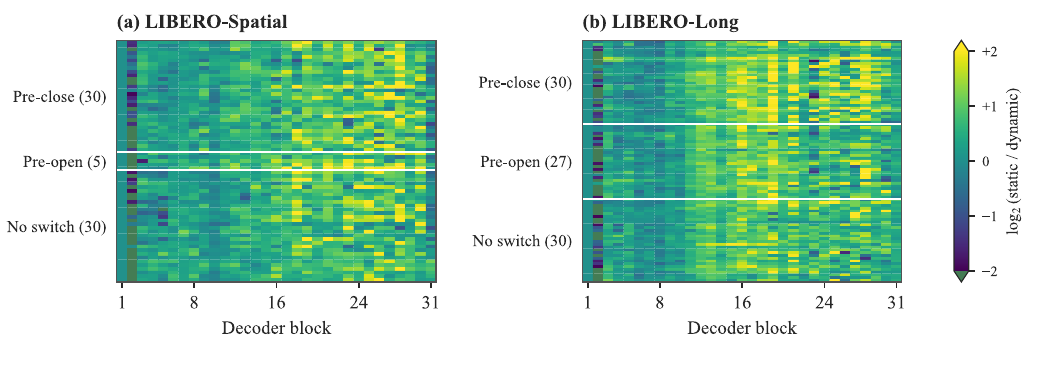}
  \caption{\textbf{Depth-wise readout comparison.} Rows are fixed observations grouped by gripper phase. The colorbar shows the base-2 log-ratio of the Static-128 error to the jointly trained Dynamic-128 error, saturated at $\pm2$.}
  \label{fig:readout}
\end{figure}

\paragraph{Fidelity under the policy's own queries.}
The diagnostic in Eq.~\eqref{eq:read} measures the readout error from the narrow K/V under each student's current queries. Figure~\ref{fig:diagnostics} compares Static-128 with the version trained with both readout and action supervision. The jointly trained pathway reduces median action-slot mismatch in most mid-to-late blocks on Long and lowers action MAE across all three gripper phases. Figure~\ref{fig:readout} shows the per-observation variation across depth.

\begin{figure}[!htb]
  \centering
  \includegraphics[width=.89\textwidth]{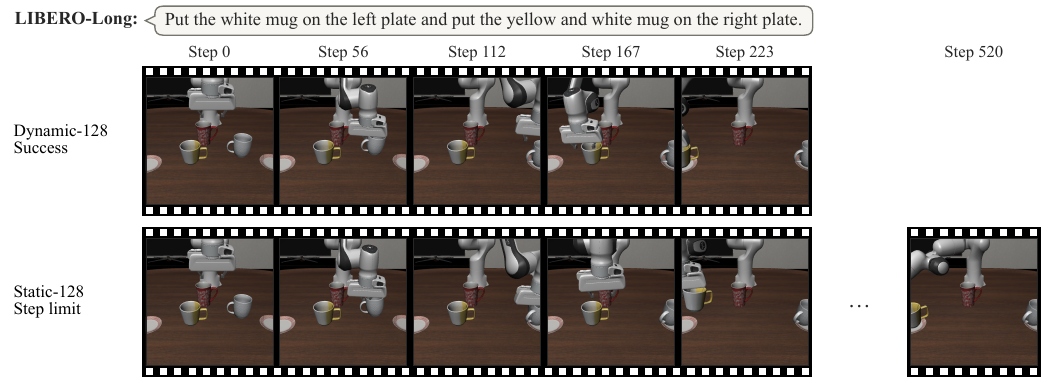}
  \caption{\textbf{Paired two-object placement on LIBERO-Long.}
  Static-128 and Dynamic-128 start from the same official initial state (task 5, state 0) and each use 64 full-width visual positions per observation. Snapshots are aligned by control step until Dynamic-128 succeeds at step 223. Static-128 reaches the 520-step limit.}
  \label{fig:longpair}
\end{figure}

On Long, Static-128 succeeds on 83/100 episodes, Dynamic-128 trained on readouts on 90/100, and Dynamic-128 with action supervision on 96/100. In the comparison of the static and jointly trained endpoints, 14 failures become successes and one success becomes a failure, a paired net gain of 13 points (95\% task-bootstrap interval $[3,26]$). The two endpoints also differ in trainable capacity and supervision, leaving the contribution of the attention-dependent update unresolved. Five tasks have net gains, with the largest gains on tasks 5 and 7 (one-based). Figure~\ref{fig:longpair} shows one such gain. On Spatial the two endpoints succeed on 100/100 and 99/100 episodes (difference $-1$ point, interval $[-3,0]$).

\begin{figure}[!ht]
  \centering
  \includegraphics[width=.86\textwidth]{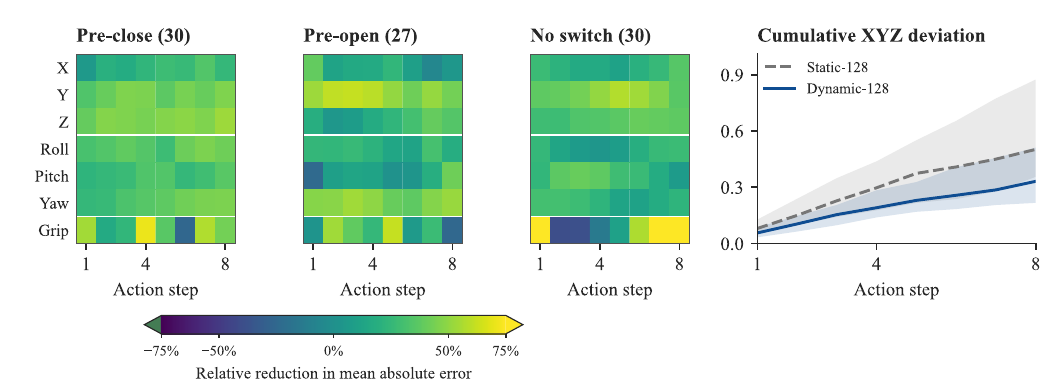}
  \caption{\textbf{Action-chunk fidelity under static and jointly trained narrow states.}
  The first three panels show the reduction in mean absolute error relative to Static-128 for each step and channel, conditioned on the phase of the dense Long observation. The right panel shows the median and interquartile range of cumulative XYZ error, pooling the 87 Long observations.}
  \label{fig:actionchunk}
\end{figure}

Figure~\ref{fig:actionchunk} resolves the improvement by step and action channel. On Long, mean absolute error falls in 161 of 168 phase--step--channel cells, with mixed outcomes on the continuous gripper channel. The median magnitude of the accumulated XYZ command error at step eight falls from 0.502 to 0.332. The prefix measurements track translation-command drift in policy units.

\paragraph{Action supervision and narrow width.}
From a common readout checkpoint, we train Dynamic-128 with readout supervision alone or with the joint objective. Both branches use the same 16-epoch budget and development selection rule (Appendix~\ref{app:training}). On the 87 matched Long observations, action MAE is 0.03487 for Static-128, 0.02274 for the readout-only branch, and 0.02236 for the joint branch. The readout-only branch accounts for most of the fixed-frame MAE reduction. The joint branch adds six net successes on Long ($7$ gains, $1$ loss, 95\% task-bootstrap interval $[0,13]$ points) and one on Spatial ($[{-2},4]$) in the paired rollouts. Dynamic-64 reaches 97/100 on Long and 100/100 on Spatial, one more success per suite than Dynamic-128 in this cohort.

We repeat the objective comparison on Object and Goal, each with 100 shared official initial states. Static-128, Dynamic-128 with readout supervision, and Dynamic-128 with the joint objective achieve 94, 95, and 98 successes on Object and 97, 97, and 98 on Goal. The paired gains over readout-only training are three points on Object ($[0,6]$) and one on Goal ($[{-3},6]$).

\paragraph{Readout query source on Long.}
In a separate training comparison, the two joint-objective arms use the same affine initialization, data split, rollout curriculum, and update budget. In the teacher-query arm, we substitute dense teacher queries at the wide positions in both branches of the readout loss and keep the student's wide K/V. During the action forward pass, each arm uses its own queries. A third arm uses the same fitted affines and trains the residual updates with action supervision alone over the full unroll.

The student-query and teacher-query arms succeed on 97/100 and 96/100 paired episodes, respectively (95\% task-bootstrap interval for the one-point gain $[-2,4]$). Action-only training succeeds on 94/100 episodes (student-query gain $+3$ points, interval $[-2,8]$). On 87 shared fixed observations, action MAE is 0.02382 with student queries, 0.02414 with teacher queries, and 0.03045 with action-only training. The closed-loop comparison leaves the effect of query source uncertain.

\paragraph{Hard-pruning reference.}
In an earlier four-suite evaluation with 500 official initial states per suite, Hard K128 succeeded on 496, 463, 485, and 467 episodes in Spatial, Object, Goal, and Long, respectively (95.55\% mean). Hard K64 succeeded on 485, 468, 479, and 414 episodes (92.30\% mean).

\paragraph{Width sensitivity.}
Across all 2,000 OFT episodes, width 64 achieves 96.45\% against 96.35\% for width 128. Width 64 gains nine successes on Goal and loses eight on Long (Table~\ref{tab:width-accuracy}). The four-width sweep uses the released width-128 checkpoint on the same 100 states used for the objective ablation, which trains its own width-128 model. The sweep shows no consistent monotonic trend in success (Table~\ref{tab:width-sweep}). The release and cross-backbone experiments use width 128.

\begin{table}[!ht]
  \begin{minipage}[t]{.58\textwidth}
  \caption{\textbf{OFT narrow-width comparison.} Suite columns count successes out of 500.}
  \label{tab:width-accuracy}
  \centering
  \small
  \setlength{\tabcolsep}{4.5pt}
  \begin{tabular}{rrrrrr}
  \toprule
  Width & Spatial & Object & Goal & Long & Average (\%) \\
  \midrule
  64  & 494 & 474 & 494 & 467 & 96.45 \\
  128 & 490 & 477 & 485 & 475 & 96.35 \\
  \bottomrule
  \end{tabular}
  \end{minipage}\hfill
  \begin{minipage}[t]{.37\textwidth}
  \caption{\textbf{Four-width sweep on OFT.} Successes use the same 100 official initial states for all widths within each suite.}
  \label{tab:width-sweep}
  \centering
  \small
  \begin{tabular}{rrr}
  \toprule
  Width & Spatial & Long \\
  \midrule
  32  &  98 & 96 \\
  64  & 100 & 97 \\
  128 & 100 & 98 \\
  256 & 100 & 96 \\
  \bottomrule
  \end{tabular}
  \end{minipage}
\end{table}

\section{Spatial visual attention and action-chunk diagnostics}

\begin{figure}[!ht]
  \centering
  \includegraphics[width=\textwidth]{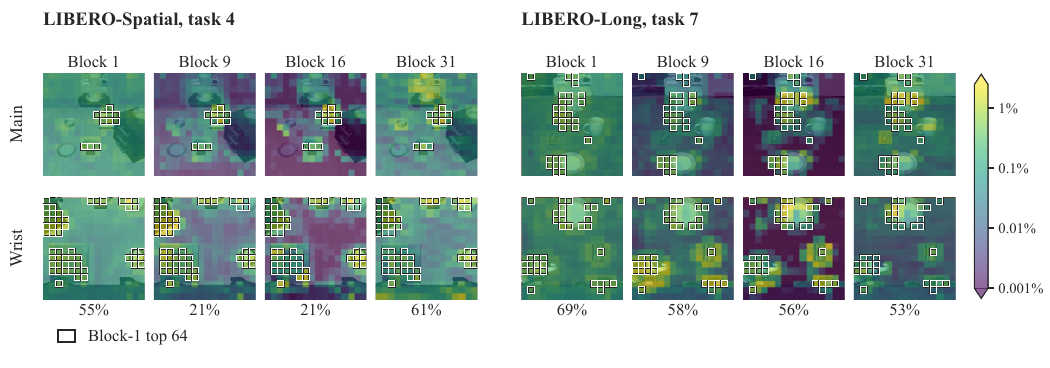}
  \caption{\textbf{Spatial footprint of visual reads.} The same main and wrist frames are shown at four decoder blocks, with the measured $16\times16$ patch probabilities overlaid on a shared logarithmic scale. Attention is normalized jointly over both views within each block. Outlines mark the fixed block-1 top 64 across both cameras. The percentages show the visual attention outside those positions.}
  \label{fig:patchattention}
\end{figure}

The spatial-PCA selections in Figure~\ref{fig:motivation} are recomputed from the archived RGB observations, instructions, and robot states using the frozen decoder. Both images match their attention-archive hashes, and the dense policy reproduces the archived action chunk exactly on all 40 observations. Figure~\ref{fig:patchattention} shows per-patch attention with outlines for the early attention top 64. For each displayed suite, we choose the observation whose final-block mass outside that set is closest to its suite median. Across the 40 observations, the median wrist-camera share changes from 88\% at block 9 to 50\% at block 31.

For the action and readout diagnostics, we sample the first closing chunk, the first subsequent opening chunk, and one no-switch chunk from three dense rollouts per task. This archive has 65 Spatial observations (five openings) and 87 Long observations. Figure~\ref{fig:phase-attention} uses a separate coverage archive with four Spatial openings. Policies share RGB, instructions, and proprioception in replay. Relative readout errors are conditioned on each variant's own queries and wide states. Action and success metrics evaluate the entire policy.

\begin{table}[!htb]
  \caption{\textbf{Decoder-trunk matrix FLOPs per query (T).} We profile 20 queries per suite and average the four suite medians. Counts cover matrix operations with profiler estimates. The trunk scopes follow Appendices~\ref{app:timing} and~\ref{app:pi-timing}. Dashes indicate configurations outside the benchmark. VLA-Pruner uses K64 on the flow backbones. \textsuperscript{*}VLA-ADP also uses dense queries.}
  \label{tab:trunk-flops}
  \centering
  \small
  \begin{tabular}{lrrr}
  \toprule
  Method & OpenVLA-OFT & $\pi_0$ & $\pi_{0.5}$ \\
  \midrule
  % Generated from data/main_trunk_flops.json.
Dense & 8.093 & 3.719 & 4.054 \\
\textbf{CLOSURE} & 2.435 & 0.944 & 1.251 \\
VLA-ACL k64 & 2.906 & \textemdash & \textemdash \\
VLA-Pruner & 3.548 & 0.985 & 1.331 \\
FastV K64 & 2.187 & 0.887 & 1.233 \\
DivPrune K64 & 2.000 & 0.780 & 1.126 \\
SpecPrune-VLA K64 & 2.107 & 0.887 & 1.233 \\
VLA-ADP K64\textsuperscript{*} & 8.083 & 2.401 & 2.741 \\
FastV K128 & \textemdash & 1.133 & \textemdash \\
DivPrune K128 & \textemdash & 1.041 & \textemdash \\
SpecPrune-VLA K128 & \textemdash & 1.106 & \textemdash \\
VLA-ADP K128\textsuperscript{*} & \textemdash & 2.434 & \textemdash \\
 
  \bottomrule
  \end{tabular}
\end{table}

\end{document}